\documentclass[letterpaper]{article} 
\usepackage{aaai2027}
\usepackage[hyphens]{url}  
\usepackage{graphicx} 
\usepackage{natbib}  
\usepackage{caption} 
\usepackage{algorithm}
\usepackage{algorithmic}

\usepackage{newfloat}
\usepackage{listings}
\DeclareCaptionStyle{ruled}{labelfont=normalfont,labelsep=colon,strut=off} 
\floatstyle{ruled}
\newfloat{listing}{tb}{lst}{}
\floatname{listing}{Listing}

\usepackage{booktabs}
\usepackage{multirow}
\usepackage{amsmath}
\usepackage[table]{xcolor}
\usepackage{amsfonts}
\usepackage{tabularx}
\usepackage{array}

\title{MIRROR: Motion-Internalized Reasoning with Reciprocal On-Policy Reinforcement for Unified Motion Generation and Understanding}
\author{
    Wenhao Shen\textsuperscript{\rm 1},
    Hao Wang\textsuperscript{\rm 2}\corresponding,
    Nanjie Yao\textsuperscript{\rm 2},
    Shanshan Zhao\textsuperscript{\rm 3},
    Qing-Guo Chen\textsuperscript{\rm 3},\\
    Weihua Luo\textsuperscript{\rm 3},
    Guosheng Lin\textsuperscript{\rm 1}\corresponding
}

\affiliations{
    \textsuperscript{\rm 1}Nanyang Technological University, Singapore\\
    \textsuperscript{\rm 2}The Hong Kong University of Science and Technology (Guangzhou)\\
    \textsuperscript{\rm 3}Alibaba Group\\
    \{wenhao005, gslin\}@ntu.edu.sg,
    haowang@hkust-gz.edu.cn
}
\begin{document}

\maketitle

\begin{abstract}
Unified motion generation and understanding models jointly address text-to-motion generation and motion-to-text understanding. However, existing methods rely on explicit textual Chain-of-Thought (CoT) reasoning and task-specific reinforcement learning. Explicit CoT overlooks fine-grained kinematics and adds autoregressive overhead, while independent rewards limit cross-task feedback. We propose MIRROR, combining Motion-Internalized Reasoning (MIR) and Reciprocal On-Policy Reinforcement (ROR). MIR learns semantic and kinematic latent reasoning states that implicitly encode textual reasoning and phase-wise motion signatures, enabling reasoning entirely during prompt prefill. ROR couples both tasks through reciprocal on-policy cycles, allowing generation and understanding to improve each other during training. Extensive experiments show that MIRROR achieves state-of-the-art performance among unified models in both motion generation and understanding.
\end{abstract}

\begin{links}
    \link{Project Page}{https://shenwenhao01.github.io/mirror/}
\end{links}

\section{Introduction}

Text-to-motion generation (T2M) and motion-to-text understanding (M2T) are naturally complementary: T2M translates language into motion, whereas M2T describes motion back into linguistic descriptions. This bidirectional mapping is central to applications such as animation, human-computer interaction, and embodied AI. Since both tasks require modeling the correspondence between action semantics and motion dynamics, their joint formulation is both intuitive and mutually beneficial. Motivated by this, recent studies propose unified architectures that integrate both tasks within a single framework~\cite{jiang2023motiongpt, li2026llamo}.

Recent approaches incorporate Chain-of-Thought (CoT) reasoning to improve structured prediction~\cite{ouyang2026motionr1, Wang2026unimo, wang2026morl}. 
However, their textual CoT remains inherently ambiguous: it decomposes instructions into high-level semantic steps, but still fails to represent detailed temporal and kinematic dynamics, such as joint coordination, weight shifts, or motion intensity. 
Moreover, generating intermediate reasoning tokens autoregressively introduces substantial inference overhead.

Meanwhile, reinforcement learning has been explored to refine motion-language models through task-specific rewards~\cite{Wang2026unimo, wang2026morl, li2026irgMotionLLM}. 
However, existing methods typically optimize T2M and M2T independently. Despite sharing a unified backbone, this isolated optimization constrains motion-language alignment and leaves the inverse relationship between generation and understanding under-exploited. Consequently, improvements in one task cannot directly reinforce the other.

To address these issues, we propose MIRROR, a unified framework for motion generation and understanding that combines motion-grounded latent reasoning with reciprocal T2M-M2T learning. 
At its core, Motion-Internalized Reasoning (MIR) replaces explicit CoT with semantic and kinematic latent reasoning blocks that capture complementary aspects of human behavior.
The semantic branch reconstructs textual reasoning traces through a training-only decoder, encouraging the latent representation to capture high-level behavioral semantics. In parallel, the kinematic branch predicts phase-wise motion signatures that summarize local motion states and provide direct supervision on movement dynamics. During inference, both auxiliary decoders are discarded, and reasoning is carried out entirely in the latent space during prompt prefill. This design avoids the autoregressive cost of explicit CoT while preserving its reasoning benefits. By grounding T2M and M2T in a shared latent reasoning space, MIRROR enables more faithful motion generation and more accurate motion understanding.

Building on MIR, we propose Reciprocal On-Policy Reinforcement (ROR) to convert the bidirectional T2M-M2T mapping into reciprocal feedback within a single policy. In a T2M rollout, generated motions are re-captioned, and semantic recoverability is assessed by comparing the original and reconstructed descriptions. Conversely, in an M2T rollout, generated captions are translated back into motion to evaluate motion preservation. 
In addition, we adopt a signature reward to compare the cross-segment variations in the reconstructed and ground-truth motion signatures, assessing whether the motion round trip preserves overall variation in body dynamics.
As the policy evolves, improved understanding promotes semantically faithful motion generation, while improved generation encourages descriptions that better preserve motion dynamics.

\begin{figure*}[t]
    \centering
    \includegraphics[width=0.95\linewidth]{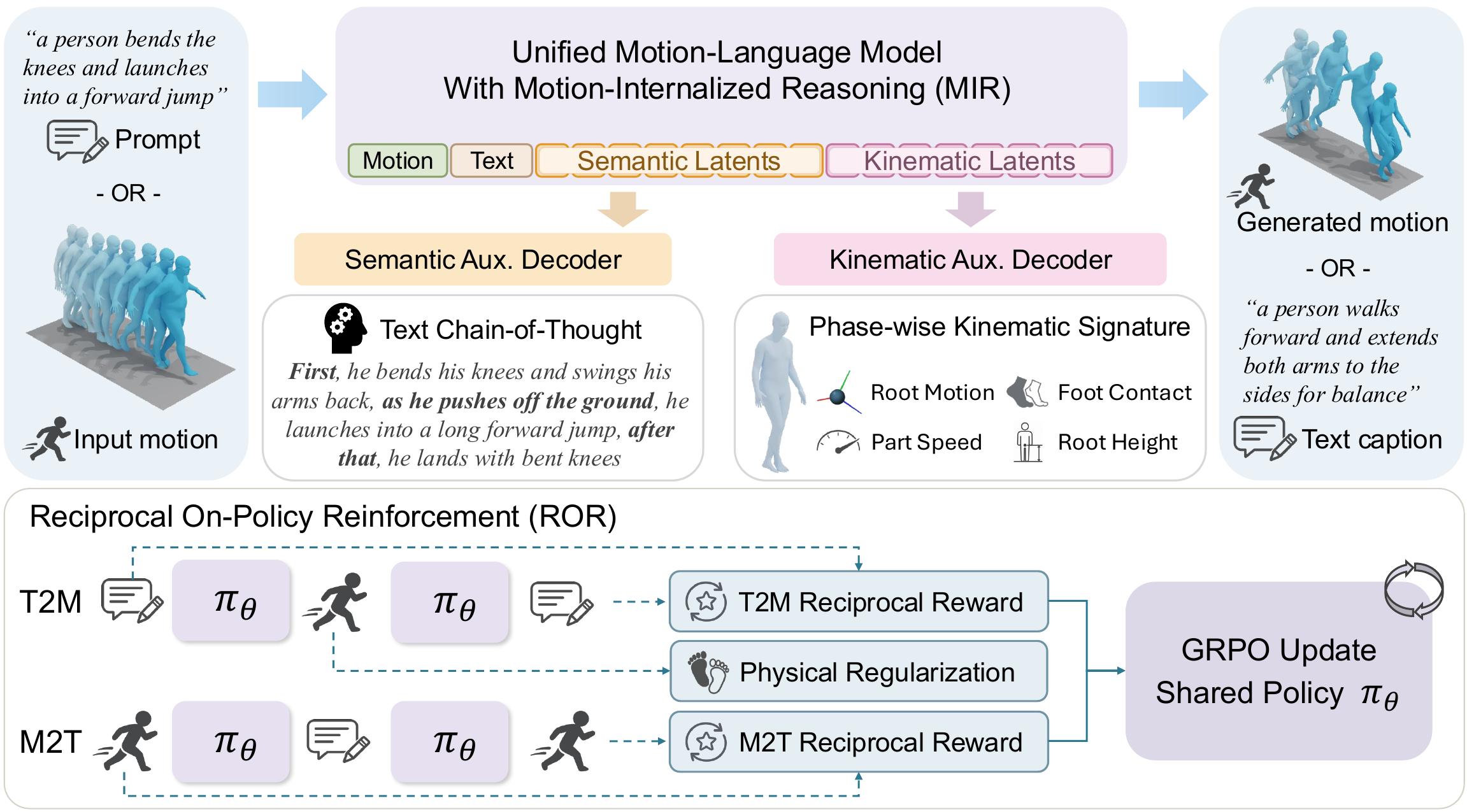}
    \caption{Overview of MIRROR. A unified motion-language model $\pi_{\theta}$ performs T2M and M2T with Motion-Internalized Reasoning (MIR), which inserts semantic and kinematic latent tokens before the final response. Training-only auxiliary decoders supervise these latents via textual CoT reconstruction and phase-wise kinematic signature prediction. At inference, reasoning occurs during prompt prefill. Reciprocal On-Policy Reinforcement (ROR) further couples the two tasks through bidirectional reciprocal rewards and updates the shared policy using GRPO.}
\label{fig:overview}
\end{figure*}

Experiments demonstrate that MIRROR consistently improves both T2M and M2T, achieving state-of-the-art performance among unified motion generation and understanding methods. 
In summary, our contributions are threefold:

\begin{itemize}

\item We propose Motion-Internalized Reasoning (MIR), which implicitly encodes complementary semantic and kinematic reasoning states while eliminating costly explicit CoT decoding at inference.

\item We introduce Reciprocal On-Policy Reinforcement (ROR), which jointly optimizes T2M and M2T through bidirectional on-policy feedback within a single policy.

\item Our unified model, MIRROR, achieves state-of-the-art performance among unified motion models, with consistent gains in both generation and understanding.

\end{itemize}
\section{Related Work}

\subsubsection{Motion Generation and Understanding.}

Text-to-motion (T2M) generates motions from text, while motion-to-text (M2T) describes motions in language. Early T2M methods adopt deterministic mappings~\cite{ghosh2021synthesis, ahuja2019language2pose}, but often produce limited motion diversity. Stochastic approaches subsequently become dominant, including VAE-based methods~\cite{petrovich2022temos, guo2022HumanML3DT2M}, diffusion-based models~\cite{tevet2023mdm, zhang2024motiondiffuse, chen2023mld}, and token-based models~\cite{guo2024momask}. More recent approaches~\cite{meng2025rethinking, he2026molingo} further combine continuous generative modeling with masked autoregression.
For motion understanding, TM2T~\cite{guo2022tm2t} formulates motion generation and captioning as translation between discrete motion and language tokens, while LaMP~\cite{li2025lamp} improves motion captioning through language-motion pretraining. However, these methods typically focus on one direction or rely on separately optimized mappings, underutilizing motion–language correspondence.

Recent works therefore explore unified motion generation and understanding. MotionGPT~\cite{jiang2023motiongpt} and AvatarGPT~\cite{zhou2024avatargpt} discretize motion into tokens and solve multiple motion-language tasks with a shared language model. MG-MotionLLM~\cite{wu2025mgmotionllm} further captures motion semantics at multiple granularities, while MotionGPT3~\cite{zhu2026motiongpt3} introduces modality-specific representations to mitigate conflicts between language and motion modeling. 
Dual Reciprocal Learning~\cite{liang2025drl} connects separate T2M and M2T models via bidirectional cycles, using motion reconstruction followed by reinforcement learning on text reconstruction.
Our ROR jointly optimizes both tasks in a unified model.
It uses on-policy rollouts with semantic and kinematic reciprocal rewards to enable dynamic mutual improvement between generation and understanding.

\subsubsection{Reasoning in Motion-Language Models.}
Recent studies introduce explicit reasoning into motion modeling. Motion-R1~\cite{ouyang2026motionr1} decomposes complex text into structured action plans and optimizes T2M generation via reinforcement learning. UniMo~\cite{Wang2026unimo} extends textual CoT reasoning and GRPO to unified models, while MoRL~\cite{wang2026morl} incorporates task-specific reasoning with verifiable rewards. IRG-MotionLLM~\cite{li2026irgMotionLLM} further interleaves motion generation, assessment, and refinement to iteratively improve T2M results. Although effective, these methods rely on natural language reasoning, which remains too coarse to capture fine-grained motion details and incurs additional inference overhead.
Think Before You Move~\cite{qian2025think} introduces LMR, which autoregressively generates motion planning latents for T2M and focuses on T2M only.
In contrast, MIRROR performs semantic and kinematic reasoning during prompt prefill, supporting both T2M and M2T.
\section{Method}

\subsection{Overview}

As illustrated in Fig.~\ref{fig:overview}, MIRROR builds on a unified autoregressive motion-language backbone for both text-to-motion generation (T2M) and motion-to-text understanding (M2T). Motion-Internalized Reasoning (MIR) introduces semantic and kinematic latent tokens, whose representations are shaped by training-only auxiliary decoders to support implicit semantic and motion reasoning (Sec.~\ref{sec:mir}). Reciprocal On-Policy Reinforcement (ROR) further couples the two tasks through bidirectional on-policy feedback optimized with GRPO (Sec.~\ref{sec:ror}). After staged training (Sec.~\ref{sec:training}), the auxiliary decoders are discarded at inference, leaving only the unified backbone integrated with latent tokens.

\subsubsection{Unified Motion and Language Modeling.}
\label{sec:unified_modeling}
To unify natural language and human motion, MIRROR is instantiated upon a pretrained large language model (LLM). We retain its native text tokenizer and employ a frozen vector-quantized variational autoencoder (VQ-VAE)~\cite{Wang2026unimo, wu2025motionagent, zhang2023t2mgpt} to discretize continuous motion sequences. 
Formally, given a motion sequence $\mathbf{m}\in\mathbb{R}^{T\times D}$, the VQ-VAE encoder produces a temporally downsampled latent representation
\begin{equation}
\mathbf{z}=E(\mathbf{m})\in\mathbb{R}^{T'\times d},
\qquad T'=T/l,
\end{equation}
where $l$ denotes temporal downsampling factor and $d$ is latent dimension. Each latent vector is subsequently quantized into a sequence of discrete codebook indices. These indices are mapped to dedicated motion tokens that expand the LLM vocabulary, with special boundary tokens (\texttt{<Motion>} and \texttt{</Motion>}) delineating motion spans. By framing both modalities as discrete tokens, a single transformer backbone seamlessly accommodates both T2M and M2T tasks.

\subsection{Motion-Internalized Reasoning}
\label{sec:mir}
The unified backbone directly maps between text and motion without intermediate reasoning. Explicit textual CoT introduces semantic planning, but remains coarse for modeling temporal and kinematic details. Our MIR instead internalizes reasoning into two complementary latent blocks. Semantic latents encode high-level action semantics, while kinematic latents model phase-wise motion dynamics. Training-only auxiliary decoders shape these representations with semantic and motion-grounded supervision, improving both motion generation and understanding without autoregressive CoT decoding at inference.

\subsubsection{Latent Token Design.}
MIR inserts two fixed-length latent-token blocks before the final response:
\begin{equation}
    \mathbf{Z}^{s}
    =
    [z^{s}_{1},\ldots,z^{s}_{K_s}],
    \qquad
    \mathbf{Z}^{k}
    =
    [z^{k}_{1},\ldots,z^{k}_{K_k}].
\end{equation}
Both T2M and M2T follow the same sequence layout,
\begin{equation}
[\mathbf{u},\mathbf{Z}^{s},\mathbf{Z}^{k},\mathbf{y}],
\end{equation}
where $\mathbf{u}$ denotes the task instruction and input, and $\mathbf{y}$ is the final motion-token sequence or textual response. The latent tokens act as fixed placeholders whose contextualized representations are formed by attending to the preceding textual or motion input. Unlike explicit CoT, they are processed during prompt prefill and require no autoregressive generation of intermediate reasoning tokens.

Given the shared backbone $F_\theta$, we extract the last-layer hidden states $\mathbf{H}$ at the semantic and kinematic latent positions indexed by $\mathcal{I}_{s}$ and $\mathcal{I}_{k}$:
\begin{equation}
    \mathbf{H}^{s}
    =
    \mathbf{H}[\mathcal{I}_{s}],
    \quad
    \mathbf{H}^{k}
    =
    \mathbf{H}[\mathcal{I}_{k}],
    \quad
    \mathbf{H}
    =
    F_\theta([\mathbf{u},\mathbf{Z}^{s},\mathbf{Z}^{k}]).
\end{equation}
The two representations are routed to the language and kinematic auxiliary decoders, respectively. 
The latent positions are excluded from the main next-token prediction loss and are instead shaped by the corresponding auxiliary objectives.

\subsubsection{Semantic Auxiliary Decoder.}

The semantic auxiliary decoder encourages the semantic latent states to preserve temporally structured action semantics. Specifically, we first map $\mathbf{H}^{s}$ into the embedding space of the auxiliary decoder using a semantic projector $\widetilde{\mathbf{H}}^{s} = P_s(\mathbf{H}^{s})$.
The projected representations then serve as a continuous prefix to the semantic auxiliary decoder $D_s$, which autoregressively reconstructs a motion-consistent textual reasoning trace~\cite{lu2026onevl}.

Given the target text CoT sequence
$\mathbf{r}=[r_1,\ldots,r_{L_r}]$, we train the decoder with standard next-token prediction loss:
\begin{equation}
    \mathcal{L}_{\mathrm{sem}}
    =
    -\sum_{t=1}^{L_r}
    \log p_{D_s}
    \left(
    r_t
    \mid
    r_{<t},
    \widetilde{\mathbf{H}}^{s}
    \right).
\end{equation}
This objective encourages the semantic latents to encode the structured action decomposition and semantic intent contained in the textual reasoning trace. The auxiliary decoder is used only during training and discarded at inference.

\subsubsection{Kinematic Auxiliary Decoder.}
While semantic reasoning captures high-level linguistic abstractions, language remains too coarse to capture fine-grained temporal and kinematic details.
To this end, we introduce kinematic latents as a motion-native reasoning space that provides direct guidance for both motion generation and understanding. To supervise these latents, we derive a segmented kinematic signature from each motion that captures phase-wise body dynamics and temporal progression.

Concretely, we uniformly partition each motion sequence into $K$ temporal segments and construct a phase-wise kinematic signature
\begin{equation}
    \mathbf{S}(\mathbf{m})=[\mathbf{s}_1,\ldots,\mathbf{s}_K]\in\mathbb{R}^{K\times C}.
\end{equation}
Each $\mathbf{s}_k$ comprises the mean joint speeds of five body parts (two legs, torso, and two arms), signed root yaw velocity, local forward and lateral root velocities, bilateral foot-contact ratios, mean root height, and whole-body mean joint speed. All statistics are computed directly from the corresponding motion segment and normalized using dataset-level statistics. Together, they characterize regional motion intensity, turning and planar locomotion, foot-support patterns, body elevation, and overall activity in each motion phase.

To encourage the kinematic latents to encode fine-grained motion information captured by the signature, we train a kinematic auxiliary decoder $D_k$ to reconstruct the segmented signature from the kinematic hidden states $\mathbf{H}^{k}$. $\mathbf{H}^{k}$ is first projected as $\widetilde{\mathbf{H}}^{k}=P_k(\mathbf{H}^{k})$, after which a shared MLP independently predicts each segment as $\widehat{\mathbf{s}}_k=D_k(\widetilde{\mathbf{h}}^{k}_k)$. We intentionally omit cross-segment communication, which empirically leads to over-smoothed signature predictions.

We optimize the kinematic decoder $D_k$ using $\mathcal{L}_{\mathrm{rec}}=\operatorname{SmoothL1}(\widehat{\mathbf{S}},\mathbf{S})$ and further introduce $\mathcal{L}_{\mathrm{var}}=\operatorname{SmoothL1}(\operatorname{Std}_{k}(\widehat{\mathbf{S}}),\operatorname{Std}_{k}(\mathbf{S}))$ to prevent temporally collapsed predictions, where $\operatorname{Std}_{k}$ computes the standard deviation of each signature dimension across temporal segments. The final kinematic objective is
\begin{equation}
\mathcal{L}_{\mathrm{kin}}=\mathcal{L}_{\mathrm{rec}}+\lambda_{\mathrm{var}}\mathcal{L}_{\mathrm{var}}.
\end{equation}

\subsection{Reciprocal On-Policy Reinforcement}
\label{sec:ror}

Although MIR provides a shared, motion-grounded reasoning space for T2M and M2T, conventional training still optimizes them as separate mappings. Our ROR couples the two directions into reciprocal on-policy cycles, where outputs from one direction are evaluated through the reverse mapping. This turns generation and understanding into mutual supervision, enabling them to improve jointly.

\begin{figure*}[t]
    \centering
    \includegraphics[width=1.0\linewidth]{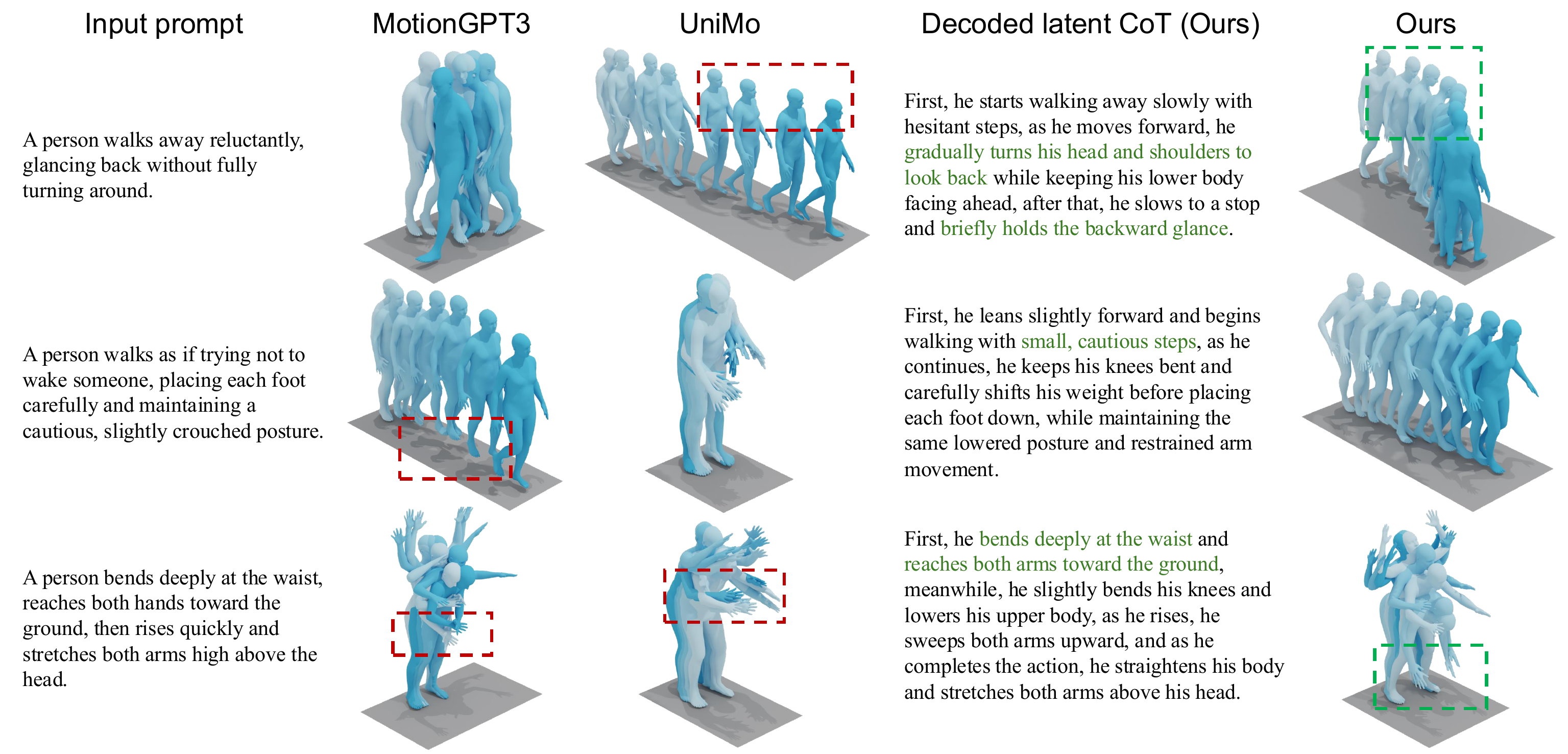}
    \caption{Qualitative T2M comparison with unified models MotionGPT3~\cite{zhu2026motiongpt3} and UniMo~\cite{Wang2026unimo}. We also show text CoT decoded from our semantic latent. Mesh colors progress from light to dark over time.}
\label{fig:t2m_qualitative}
\end{figure*}

\subsubsection{Reciprocal On-Policy Rollouts.}

Given a paired caption $\mathbf{x}$ and motion $\mathbf{m}$, ROR constructs two reciprocal cycles using the current policy $\pi_\theta$:
\begin{equation}
\mathbf{x}\xrightarrow{\pi_\theta}\widehat{\mathbf{m}}\xrightarrow{\pi_\theta}\widetilde{\mathbf{x}}, \qquad \mathbf{m}\xrightarrow{\pi_\theta}\widehat{\mathbf{x}}\xrightarrow{\pi_\theta}\widetilde{\mathbf{m}}.
\end{equation}
The T2M cycle evaluates whether the generated motion preserves sufficient semantic information to recover the source caption, while the M2T cycle assesses whether the generated caption retains sufficient motion information to reconstruct the source motion. ROR optimizes the policy using Group Relative Policy Optimization (GRPO)~\cite{shao2024deepseekmath}. For each prompt, we sample a group of candidate outputs from the current policy and complete the corresponding inverse rollouts with the same policy.

Based on the reciprocal rollouts, we define two reciprocal rewards that evaluate cycle consistency through the corresponding inverse task.

\subsubsection{T2M Reciprocal Reward.} Given the generated motion $\widehat{\mathbf{m}}$ and its recovered caption $\widetilde{\mathbf{x}}$, we evaluate whether the semantics of the source caption can be recovered from the generated motion:
\begin{equation}
r_{\mathrm{rec}}^{\mathrm{T2M}}=\operatorname{Sim}_{\mathrm{text}}(\widetilde{\mathbf{x}},\mathbf{x}),
\end{equation}
where $\operatorname{Sim}_{\mathrm{text}}$ denotes the cosine similarity between features extracted by a frozen text encoder~\cite{radford2021clip}. This reward favors motions that retain sufficiently clear action semantics for inverse captioning.

\subsubsection{M2T Reciprocal Reward.} Given the generated caption $\widehat{\mathbf{x}}$ and its reconstructed motion $\widetilde{\mathbf{m}}$, we evaluate whether the caption preserves the information required to recover the source motion:
\begin{equation}
r_{\mathrm{rec}}^{\mathrm{M2T}}=\operatorname{Sim}_{\mathrm{motion}}(\widetilde{\mathbf{m}},\mathbf{m})+\lambda_{\mathrm{sig}}r_{\mathrm{sig}}(\widetilde{\mathbf{m}},\mathbf{m}),
\end{equation}
where $\operatorname{Sim}_{\mathrm{motion}}$ is the cosine similarity between features extracted by a fixed motion encoder~\cite{guo2022HumanML3DT2M}. 
To complement this global embedding similarity, we further compare the variations of their kinematic signatures:
\begin{equation}
r_{\mathrm{sig}}(\widetilde{\mathbf{m}},\mathbf{m})=-\left\|\operatorname{Std}_{k}\mathbf{S}(\widetilde{\mathbf{m}})-\operatorname{Std}_{k}\mathbf{S}(\mathbf{m})\right\|_{1}.
\end{equation}
This term encourages the generated caption to preserve variations in body dynamics across motion phases, while avoiding direct segment-wise matching that would penalize temporally shifted yet semantically faithful reconstructions.

\subsubsection{Physical Regularization.} For T2M, we additionally penalize contact-conditioned foot sliding and abrupt motion jerk:
\begin{equation}
r_{\mathrm{phy}}=-\left(p_{\mathrm{foot}}+p_{\mathrm{jerk}}\right),
\end{equation}
where $p_{\mathrm{foot}}$ measures horizontal foot movement on contact frames, while $p_{\mathrm{jerk}}$ captures unusually sharp changes in joint motion. Both penalties are normalized by statistics from real motions and clipped to $[0,1]$.
Since $r_{\mathrm{phy}}\leq 0$, it only suppresses physical artifacts without assigning positive reward to trivial static motions.

The reciprocal and physical rewards are combined with task-specific quality signals. For T2M, text-motion alignment and motion similarity evaluate semantic correspondence and consistency with the ground-truth motion. For M2T, semantic and lexical rewards measure agreement with the reference caption. An answer format reward is applied to both tasks to enforce valid outputs.

\begin{table*}[t]
\centering
\resizebox{\textwidth}{!}{
\begin{tabular}{@{}clccccccc@{}}
    \toprule
    & \multirow{2}{*}{\textbf{Methods}} & \multicolumn{3}{c}{\textbf{R-Precision} $\uparrow$} & \multirow{2}{*}{\textbf{FID} $\downarrow$} & \multirow{2}{*}{\textbf{MM-Dist} $\downarrow$} & \multirow{2}{*}{\textbf{Diversity} $\rightarrow$} & \multirow{2}{*}{\textbf{MModality} $\uparrow$} \\
    \cmidrule(lr){3-5}
    & & \textbf{Top1} & \textbf{Top2} & \textbf{Top3} & & & & \\
    \cmidrule(lr){1-9}
    & Real & $0.511^{\pm 0.003}$ & $0.703^{\pm 0.003}$ & $0.797^{\pm 0.002}$ & $0.002^{\pm 0.000}$ & $2.974^{\pm 0.008}$ & $9.503^{\pm 0.065}$ & -- \\
    \midrule
    \multirow{6}{*}{\rotatebox[origin=c]{90}{\textbf{Gen. Only}}} 
    & MDM~\cite{tevet2023mdm} & $0.320^{\pm 0.005}$ & $0.498^{\pm 0.004}$ & $0.611^{\pm 0.007}$ & $0.544^{\pm 0.044}$ & $5.566^{\pm 0.027}$ & $\underline{9.559}^{\pm 0.086}$ & $\mathbf{2.799}^{\pm 0.072}$ \\
    & T2M-GPT~\cite{zhang2023t2mgpt} & $0.491^{\pm 0.003}$ & $0.680^{\pm 0.003}$ & $0.775^{\pm 0.002}$ & $0.116^{\pm 0.004}$ & $3.118^{\pm 0.011}$ & $9.761^{\pm 0.081}$ & $1.856^{\pm 0.011}$ \\
    & MoMask~\cite{guo2024momask} & $0.521^{\pm 0.002}$ & $0.713^{\pm 0.002}$ & $0.807^{\pm 0.002}$ & $\underline{0.045}^{\pm 0.002}$ & $2.958^{\pm 0.008}$ & $9.620^{\pm 0.064}$ & $1.241^{\pm 0.040}$ \\
    & MoMask++~\cite{guo2025snapmogen} & $\underline{0.528}^{\pm 0.003}$ & $0.718^{\pm 0.003}$ & $0.811^{\pm 0.002}$ & $0.072^{\pm 0.003}$ & $2.912^{\pm 0.008}$ & -- & $1.227^{\pm 0.046}$ \\
    & Motion-R1~\cite{ouyang2026motionr1} & $0.515^{\pm 0.003}$ & $\underline{0.719}^{\pm 0.002}$ & $\underline{0.818}^{\pm 0.002}$ & $0.201^{\pm 0.004}$ & $\underline{2.854}^{\pm 0.010}$ & $10.026^{\pm 0.075}$ & $\underline{2.317}^{\pm 0.105}$ \\
    & MotionHiFlow~\cite{li2026motionhiflow} & $\mathbf{0.563}^{\pm 0.003}$ & $\mathbf{0.754}^{\pm 0.003}$ & $\mathbf{0.843}^{\pm 0.003}$ & $\mathbf{0.032}^{\pm 0.002}$ & $\mathbf{2.691}^{\pm 0.009}$ & $\mathbf{9.504}^{\pm 0.071}$ & -- \\
    \midrule
    \multirow{10}{*}{\rotatebox[origin=c]{90}{\textbf{Unified}}} & TM2T~\cite{guo2022tm2t} & $0.424^{\pm 0.003}$ & $0.618^{\pm 0.003}$ & $0.729^{\pm 0.002}$ & $1.501^{\pm 0.017}$ & $3.467^{\pm 0.011}$ & $8.589^{\pm 0.076}$ & $\mathbf{2.424}^{\pm 0.093}$ \\
    & MotionGPT~\cite{jiang2023motiongpt} & $0.492^{\pm 0.003}$ & $0.681^{\pm 0.003}$ & $0.778^{\pm 0.002}$ & $0.232^{\pm 0.008}$ & $3.096^{\pm 0.008}$ & $\mathbf{9.528}^{\pm 0.071}$ & $2.008^{\pm 0.084}$ \\
    & MotionChain~\cite{jiang2024motionchain} & $0.504^{\pm 0.003}$ & $0.695^{\pm 0.003}$ & $0.790^{\pm 0.003}$ & $0.248^{\pm 0.009}$ & $3.033^{\pm 0.010}$ & $\underline{9.470}^{\pm 0.075}$ & $1.715^{\pm 0.066}$ \\
    & MotionLLM~\cite{wu2025motionagent} & $0.515^{\pm 0.004}$ & $0.691^{\pm 0.003}$ & $0.801^{\pm 0.004}$ & $0.230^{\pm 0.009}$ & $2.967^{\pm 0.020}$ & $9.908^{\pm 0.102}$ & $2.142^{\pm 0.014}$ \\
    & MotionGPT-2~\cite{wang2026motiongpt2} & $0.496^{\pm 0.002}$ & $0.691^{\pm 0.003}$ & $0.782^{\pm 0.004}$ & $0.191^{\pm 0.004}$ & $3.080^{\pm 0.013}$ & $9.860^{\pm 0.026}$ & $2.137^{\pm 0.022}$ \\
    & MotionGPT3~\cite{zhu2026motiongpt3} & $\underline{0.553}^{\pm 0.003}$ & $\underline{0.747}^{\pm 0.002}$ & $\underline{0.837}^{\pm 0.003}$ & $0.208^{\pm 0.006}$ & $\underline{2.725}^{\pm 0.008}$ & $9.700^{\pm 0.096}$ & $1.018^{\pm 0.038}$ \\
    & UniMo~\cite{Wang2026unimo} & $0.539^{\pm 0.003}$ & $0.738^{\pm 0.002}$ & $0.831^{\pm 0.002}$ & $\underline{0.177}^{\pm 0.004}$ & $2.768^{\pm 0.010}$ & $10.042^{\pm 0.076}$ & $1.924^{\pm 0.080}$ \\
    & IRG-MotionLLM~\cite{li2026irgMotionLLM} & $0.535^{\pm 0.002}$ & $0.725^{\pm 0.002}$ & $0.820^{\pm 0.002}$ & $0.242^{\pm 0.006}$ & $2.785^{\pm 0.006}$ & $9.900^{\pm 0.094}$ & -- \\
    \cmidrule(lr){2-9}
    & Ours (SFT only) & ${0.495}^{\pm 0.003}$ & ${0.674}^{\pm 0.003}$ & ${0.775}^{\pm 0.002}$ & $\mathbf{0.163}^{\pm 0.005}$ & ${3.085}^{\pm 0.007}$ & $9.719^{\pm 0.066}$ & ${2.117}^{\pm 0.072}$ \\
    
    & Ours & $\mathbf{0.577}^{\pm 0.004}$ & $\mathbf{0.762}^{\pm 0.003}$ & $\mathbf{0.852}^{\pm 0.002}$ & ${0.188}^{\pm 0.003}$ & $\mathbf{2.672}^{\pm 0.006}$ & $9.777^{\pm 0.072}$ & $\underline{2.350}^{\pm 0.083}$ \\
    \bottomrule
\end{tabular}
}
\caption{Quantitative comparison on the HumanML3D T2M benchmark. We compare against both generation-only methods and unified models. Bold and underlined values denote the best and second-best results within each category, respectively.}
\label{tab:t2m_humanml3d}
\end{table*}

\begin{table*}[t]
\centering
\resizebox{0.78\linewidth}{!}{
\begin{tabular}{@{}clccccc@{}}
    \toprule
    & \textbf{Methods} & \textbf{BLEU@1} $\uparrow$ & \textbf{BLEU@4} $\uparrow$ & \textbf{ROUGE-L} $\uparrow$ & \textbf{CIDEr} $\uparrow$ & \textbf{BERTScore} $\uparrow$ \\
    \midrule
    \multirow{4}{*}{\rotatebox[origin=c]{90}{\textbf{Und. Only}}} 
    & LaMP-M2T~\cite{li2025lamp} & 47.8 & 13.04 & 37.1 & 28.9 & 32.7 \\
    & ToHL~\cite{lyu2025tohl} & 49.7 & 13.62 & 39.2 & \textbf{53.1} & \underline{33.1} \\
    & HiCAM2T~\cite{leite2025hicam2t} & \underline{61.8} & \underline{22.4} & \underline{47.0} & \underline{44.8} & -- \\
    & SMD~\cite{zhang2026smd} & \textbf{63.45} & \textbf{22.67} & \textbf{47.80} & -- & \textbf{45.58} \\
    \midrule
    \multirow{10}{*}{\rotatebox[origin=c]{90}{\textbf{Unified}}} & TM2T~\cite{guo2022tm2t} & 48.9 & 7.00 & 38.1 & 16.8 & 32.2 \\
    & MotionGPT~\cite{jiang2023motiongpt} & 48.2 & 12.47 & 37.4 & 29.2 & 32.4 \\
    & MotionChain~\cite{jiang2024motionchain} & 48.1 & 12.56 & 39.9 & 33.7 & 36.9 \\
    & MotionLLM~\cite{wu2025motionagent} & 54.53 & 17.65 & 48.7 & 33.74 & 42.63 \\
    & MotionGPT-2~\cite{wang2026motiongpt2} & 48.7 & 13.8 & 37.6 & 29.8 & 32.6 \\
    & MotionGPT3~\cite{zhu2026motiongpt3} & 59.08 & 19.41 & 46.17 & 28.72 & 35.23 \\
    & UniMo~\cite{Wang2026unimo} & \underline{63.10} & {19.74} & \underline{48.8} & {46.69} & \underline{54.26} \\
    & IRG-MotionLLM~\cite{li2026irgMotionLLM} & 62.05 & \underline{22.53} & 47.51 & \underline{52.4} & 42.68 \\
    \cmidrule(lr){2-7}
    & Ours (SFT only) & 60.34 & 18.85 & 47.96 & 44.62 & 53.71 \\
    & Ours & \textbf{68.77} & \textbf{26.20} & \textbf{54.23} & \textbf{58.82} & \textbf{59.71} \\
    \bottomrule
\end{tabular}
}
\caption{Quantitative comparison on the HumanML3D M2T benchmark. We compare against both task-specific methods and unified models. Bold and underlined values denote the best and second-best results within each category, respectively. }
\vspace{-10pt}
\label{tab:m2t_humanml3d}
\end{table*}

\subsection{Training and Inference}
\label{sec:training}

We train MIRROR in three stages:

\begin{itemize}
\item \textbf{Stage 1: Auxiliary Decoder Warm-up.} We freeze the motion-language backbone and train only the semantic and kinematic auxiliary decoders and their projectors. This lightweight warm-up allows the newly initialized auxiliary branches to learn their respective reconstruction targets without introducing unstable gradients into the pretrained backbone.

\item \textbf{Stage 2: MIR Supervised Fine-tuning (SFT).} We unfreeze all components and jointly optimize the backbone, projectors, and auxiliary decoders with
\begin{equation}
\mathcal{L}_{\mathrm{MIR}}=\mathcal{L}_{\mathrm{task}}+\lambda_{\mathrm{sem}}\mathcal{L}_{\mathrm{sem}}+\lambda_{\mathrm{kin}}\mathcal{L}_{\mathrm{kin}},
\end{equation}
where $\mathcal{L}_{\mathrm{task}}$ is the next-token prediction loss for both T2M and M2T. Joint training shapes the semantic and kinematic latents while preserving both task capabilities.

\item \textbf{Stage 3: Reciprocal On-Policy Reinforcement.} Finally, we apply ROR to optimize the shared backbone via reciprocal, physical, and task-specific rewards. This stage further strengthens the model's underlying bidirectional competence beyond supervised imitation.
\end{itemize}

At inference, the two auxiliary decoders and their projectors are removed, along with all reward computation and reciprocal rollouts. The semantic and kinematic latent tokens are processed during prompt prefill, and only the final motion or textual response is generated autoregressively. MIR therefore avoids the additional autoregressive decoding overhead of explicit textual CoT.
\section{Experiments}
\label{sec:exp}

\subsection{Experimental Setup}
\subsubsection{Dataset.}
We conduct experiments on HumanML3D~\cite{guo2022HumanML3DT2M}, which contains 14,616 motion clips paired with 44,970 natural-language descriptions. 
The dataset covers a wide range of daily activities, locomotion patterns, body-part movements, and temporally compositional actions, providing a diverse benchmark for both motion generation and understanding.
We further adopt the text CoT annotations constructed by UniMo~\cite{Wang2026unimo}, where Qwen2.5-VL-72B generates motion-grounded reasoning traces from paired captions and Blender-rendered motion videos.

\subsubsection{Evaluation Metrics.}
Following prior work~\cite{jiang2023motiongpt,zhu2026motiongpt3,Wang2026unimo}, we use the standard HumanML3D~\cite{guo2022HumanML3DT2M} split and the motion-captioning metrics introduced by TM2T~\cite{guo2022tm2t}. Following MotionGPT~\cite{jiang2023motiongpt}, we compute the linguistic metrics directly against the original ground-truth captions, without lemmatization or additional text normalization. This raw-reference setting is also adopted by subsequent works~\cite{jiang2024motionchain,leite2025hicam2t}.

For T2M, we report Top-1/2/3 R-Precision, FID, MM-Dist, Diversity, and Multimodality under the standard HumanML3D protocol~\cite{guo2022HumanML3DT2M}, covering text--motion alignment, distributional fidelity, and generation diversity. Results are averaged over 20 runs with 95\% confidence intervals. For M2T, we report BLEU~\cite{papineni2002bleu}, ROUGE-L~\cite{lin2004rouge}, CIDEr~\cite{vedantam2015cider}, and BERTScore~\cite{zhang2020bertscore} to measure lexical and semantic similarity between generated and reference text descriptions.

\begin{figure}[t]
    \centering
    \includegraphics[width=1.0\linewidth]{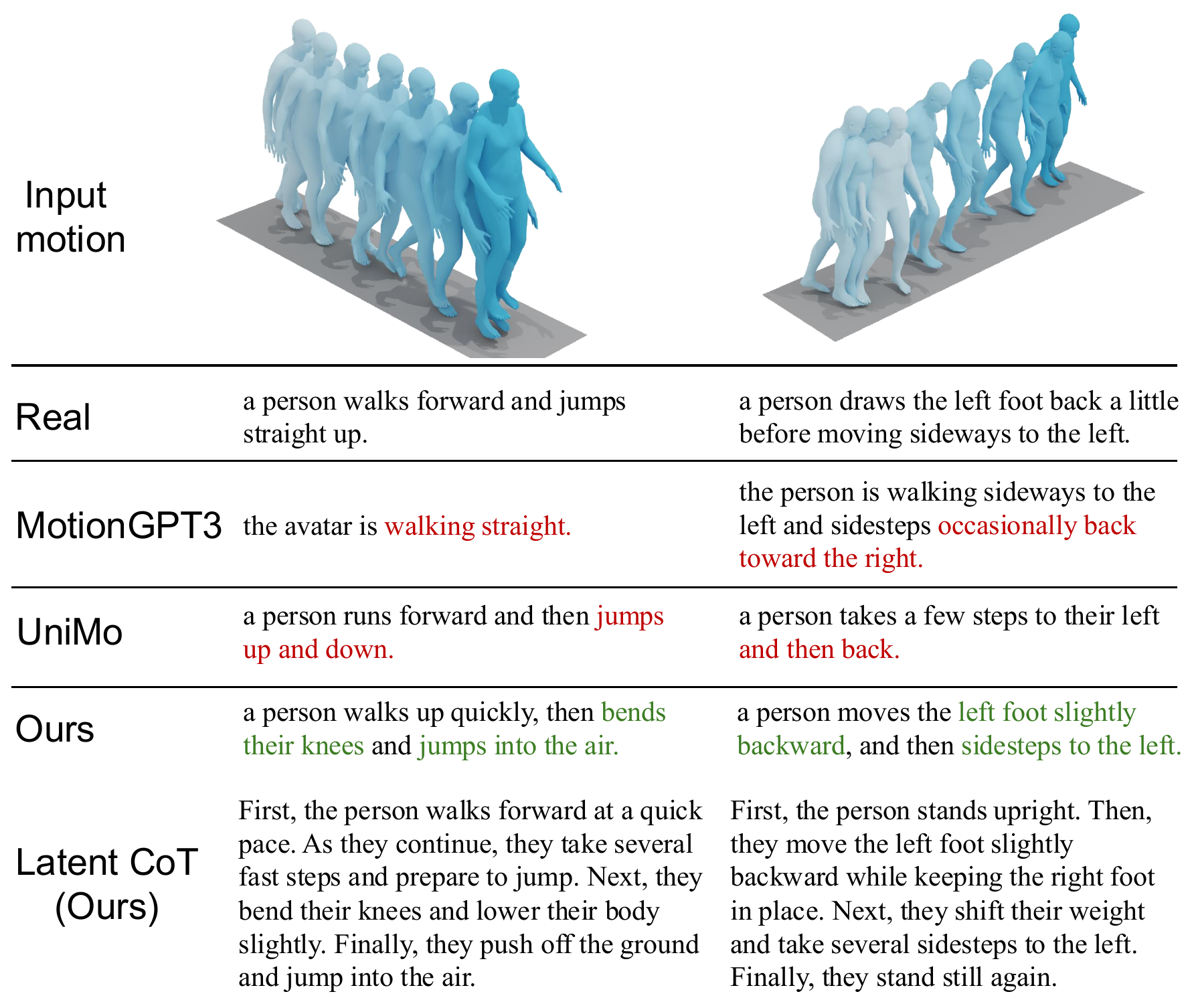}
    \caption{Qualitative M2T comparisons with unified models.}
    \label{fig:m2t_qualitative}
\end{figure}

\begin{table}[!t]
\centering
\setlength{\tabcolsep}{6pt}
\renewcommand{\arraystretch}{1.08}
\resizebox{\linewidth}{!}{
\begin{tabular}{lccccc}
    \toprule
    \multirow{2}{*}{\textbf{Methods}} & \multicolumn{2}{c}{\textbf{T2M}} & \multicolumn{3}{c}{\textbf{M2T}} \\
    \cmidrule(lr){2-3} \cmidrule(l){4-6}
    & \textbf{R-Top1} $\uparrow$ & \textbf{MM-Dist} $\downarrow$ & \textbf{BLEU@1} $\uparrow$ & \textbf{CIDEr} $\uparrow$ & \textbf{BERTScore} $\uparrow$ \\
    \midrule
    \textbf{MIRROR (Ours)} & \textbf{0.577} & \textbf{2.672} & \textbf{68.77} & \textbf{58.82} & \textbf{59.71} \\
    \quad \textit{w/o reasoning} & 0.509 & 2.985 & 62.96 & 49.10 & 53.72 \\
    \quad \textit{w/ explicit CoT} & 0.542 & 2.738 & 63.64 & 50.92 & 55.75 \\
    \quad \textit{w/ aux. supervision only} & 0.467 & 3.375 & 57.17 & 42.89 & 51.38 \\
    \quad \textit{w/o semantic latent} & 0.545 & 2.815 & 65.47 & 55.70 & 57.46 \\
    \quad \textit{w/o kinematic latent} & 0.536 & 2.858 & 63.64 & 54.81 & 56.20 \\
    \quad \textit{w/o latent supervision} & 0.528 & 2.889 & 64.05 & 50.10 & 54.90 \\
    \quad \textit{w/o stage 1 warmup} & 0.563 & 2.702 & 67.42 & 56.66 & 58.41 \\
    \bottomrule
\end{tabular}
}
\caption{Ablation study of Motion-Internalized Reasoning (MIR) on HumanML3D.}
\vspace{-10pt}
\label{tab:mir_ablation}
\end{table}

\subsubsection{Implementation Details.}
Our motion-language backbone uses Qwen2.5-3B-Instruct~\cite{qwen2.5} and is initialized from the UniMo~\cite{Wang2026unimo} SFT checkpoint.
We use the frozen motion tokenizer from Motion-Agent~\cite{wu2025motionagent} with 512 codebook entries. We set $K_s=K_k=8$ and uniformly divide each motion into $K=8$ segments, each described by the 12-dimensional kinematic signature. The semantic decoder is also initialized from Qwen2.5-3B-Instruct, while the kinematic branch employs a shared two-layer MLP for segment-wise prediction. In training stage 1, we warm up the auxiliary branches for 5 epochs with the backbone frozen. In stage 2, we jointly fine-tune the entire model for 20 epochs. The backbone and the auxiliary latent decoders use learning rates of $1\times10^{-5}$ and $1\times10^{-4}$, respectively. For ROR, we train for 13,000 optimization steps using eight rollouts per prompt, a learning rate of $5\times10^{-5}$, and a KL coefficient of $2.5 \times 10^{-3}$.

\subsection{Motion Generation Results}
As shown in Tab.~\ref{tab:t2m_humanml3d}, our method achieves the strongest text--motion alignment among unified models. Compared with the strongest prior unified baseline, MotionGPT3~\cite{zhu2026motiongpt3}, our method yields relative improvements of 4.3\% on Top-1 R-Precision, while reducing MM-Dist by 1.9\%. It also surpasses previous generation-only methods on these alignment metrics, while maintaining competitive FID, diversity, and multimodality. 
These results demonstrate that our method improves semantic controllability while retaining competitive motion quality and diversity.

Fig.~\ref{fig:t2m_qualitative} shows that MIRROR better captures fine-grained actions and temporal details. 
In the first case, UniMo walks forward but misses the backward glance. 
In the second, MotionGPT3 becomes unnaturally suspended in midair, whereas our result remains grounded and conveys careful movement through a lowered posture and cautious steps.
In the last case, only MIRROR bends down to touch the ground before rising and raising both arms. 
Overall, MIRROR more faithfully preserves the specific movement details and their temporal order, rather than merely matching the coarse action.

\subsection{Motion Understanding Results}
As shown in Tab.~\ref{tab:m2t_humanml3d}, our method outperforms all prior unified models across all motion-captioning metrics, improving BLEU@4 and CIDEr over UniMo by 32.7\% and 26.0\%, respectively.
It also surpasses specialized understanding-only methods.
Together with the T2M results, these gains demonstrate the effectiveness of MIRROR for both motion generation and understanding.

Fig.~\ref{fig:m2t_qualitative} presents qualitative M2T comparisons. In the first case, MotionGPT3 omits the jump, while UniMo mistakes a single jump for repeated jumping; MIRROR correctly identifies the forward steps followed by a jump. In the second, only MIRROR captures the slight backward movement of the left foot before a sequence of leftward sidesteps. These examples highlight MIRROR's superior ability to recognize fine-grained motion details.

\subsection{Ablation Study}

\begin{table}[t]
\centering
\setlength{\tabcolsep}{6pt}
\renewcommand{\arraystretch}{1.08}
\resizebox{\linewidth}{!}{
\begin{tabular}{lccccc}
    \toprule
    \multirow{2}{*}{\textbf{Methods}} & \multicolumn{2}{c}{\textbf{T2M}} & \multicolumn{3}{c}{\textbf{M2T}} \\
    \cmidrule(lr){2-3} \cmidrule(l){4-6}
    & \textbf{R-Top1} $\uparrow$ & \textbf{MM-Dist} $\downarrow$ & \textbf{BLEU@1} $\uparrow$ & \textbf{CIDEr} $\uparrow$ & \textbf{BERTScore} $\uparrow$ \\
    \midrule
    \textbf{MIRROR (Ours)} & \textbf{0.577} & \textbf{2.672} & \underline{68.77} & \textbf{58.82} & \textbf{59.71} \\
    \quad \textit{w/o T$\rightarrow$M$\rightarrow$T reward} & 0.546 & 2.744 & 64.79 & 56.24 & 57.20 \\
    \quad \textit{w/o M$\rightarrow$T$\rightarrow$M reward} & 0.558 & 2.716 & 64.62 & 55.51 & 55.29 \\
    \quad \textit{w/o phys. reg. reward} & \underline{0.567} & \underline{2.694} & \textbf{69.09} & \underline{57.58} & \underline{59.55} \\
    \quad \textit{w/ naive GRPO} & 0.533 & 2.753 & 63.14 & 49.38 & 55.00 \\
    \quad \textit{w/ frozen reverse} & 0.526 & 2.872 & 65.63 & 52.28 & 56.07 \\
    \bottomrule
\end{tabular}
}
\caption{Ablation study of Reciprocal On-Policy Reinforcement (ROR) on HumanML3D.}
\label{tab:ror_ablation}
\end{table}

\begin{table}[t]
    \centering
    \setlength{\tabcolsep}{6pt}
    \renewcommand{\arraystretch}{1.08}
    \resizebox{\linewidth}{!}{
    \begin{tabular}{l|cc|cc}
        \toprule
        \multirow{2}{*}{\textbf{Methods}} & \multicolumn{2}{c|}{\textbf{T2M}} & \multicolumn{2}{c}{\textbf{M2T}} \\
        \cmidrule(lr){2-5}
        & \textbf{Reason. (s)} & \textbf{E2E (s)} & \textbf{Reason. (s)} & \textbf{E2E (s)} \\
        \midrule
        UniMo (AR CoT) & 1.455 & 2.274 & 1.415 & 1.728 \\
        \textbf{MIRROR (latent prefill)} & N/A & \textbf{0.527} & N/A & \textbf{0.237} \\

        \bottomrule
    \end{tabular}
    }
    \caption{Inference efficiency with per-sample latency. MIRROR avoids autoregressive CoT decoding via latent prefill.}
    \label{tab:inference_efficiency}
\end{table}

\subsubsection{Ablation on MIR.}
In Tab.~\ref{tab:mir_ablation}, we evaluate the effectiveness of MIR and its key design choices.
Direct prediction without reasoning (\textit{w/o reasoning}) reduces performance on both tasks.
Generating explicit textual reasoning traces (\textit{w/ explicit CoT}) improves over direct prediction but remains below MIRROR.
These results demonstrate the effectiveness of latent reasoning.
The \textit{w/ aux. supervision only} variant replaces latent blocks with input-token hidden states for auxiliary decoding.
MIRROR outperforms this variant, supporting the benefit of dedicated latent blocks.
The interpretable CoT and kinematic signatures decoded from these blocks further support their role in motion-grounded reasoning.
Removing either branch (\textit{w/o semantic latent} or \textit{w/o kinematic latent}) degrades performance across all metrics.
The larger drop from removing the kinematic branch highlights its importance for motion-grounded reasoning.
Retaining latent tokens without auxiliary supervision (\textit{w/o latent supervision}) also reduces performance, confirming the importance of explicit semantic and kinematic supervision.
Finally, skipping the initial warm-up (\textit{w/o stage 1 warmup}) degrades performance.
This indicates that supervised latent initialization benefits subsequent joint training and reinforcement learning.

\subsubsection{Ablation on ROR.}
Tab.~\ref{tab:ror_ablation} evaluates the reward components and reciprocal feedback in ROR.
Removing semantic feedback (\textit{w/o T$\rightarrow$M$\rightarrow$T reward}) affects T2M more, while removing motion reconstruction feedback (\textit{w/o M$\rightarrow$T$\rightarrow$M reward}) causes larger drops in M2T CIDEr and BERTScore.
Both removals degrade both tasks, supporting the benefit of bidirectional feedback.
Removing physical regularization (\textit{w/o phys. reg. reward}) degrades most metrics.
Disabling reciprocal feedback rewards (\textit{w/ naive GRPO}) substantially reduces performance, highlighting the importance of coupling generation and understanding during post-training.
Using a fixed SFT model for reverse rollouts in both directions (\textit{w/ frozen reverse}) also degrades both tasks, supporting the benefit of updating the reverse model alongside the policy.

\subsubsection{Inference Efficiency.}
Tab.~\ref{tab:inference_efficiency} measures the average per-sample inference latency on HumanML3D.  MIRROR achieves \(4.3\times\) and \(7.3\times\) speedups on T2M and M2T, respectively, with comparable GPU memory. By replacing autoregressive CoT decoding with latent prefill, MIRROR substantially improves inference efficiency.

\section{Conclusion}
We presented MIRROR, a unified framework for motion generation and understanding. MIR replaces explicit textual CoT with semantic and kinematic latent reasoning, eliminating autoregressive reasoning overhead. ROR further couples T2M and M2T through reciprocal on-policy feedback, enabling mutual improvement. Extensive experiments demonstrate our state-of-the-art performance among unified motion-language models.

\section*{Acknowledgments}
This research is supported by the RIE2025 Industry Alignment Fund -- Industry Collaboration Projects (IAF-ICP) (Award I2301E0026), administered by A*STAR, as well as supported by Alibaba Group and NTU Singapore through Alibaba-NTU Global e-Sustainability CorpLab (ANGEL).

\bibliography{main}

\begin{thebibliography}{43}
\providecommand{\natexlab}[1]{#1}

\bibitem[{Ahuja and Morency(2019)}]{ahuja2019language2pose}
Ahuja, C.; and Morency, L.-P. 2019.
\newblock Language2pose: Natural language grounded pose forecasting.
\newblock In \emph{2019 International conference on 3D vision (3DV)}, 719--728. IEEE.

\bibitem[{Chen et~al.(2023)Chen, Jiang, Liu, Huang, Fu, Chen, and Yu}]{chen2023mld}
Chen, X.; Jiang, B.; Liu, W.; Huang, Z.; Fu, B.; Chen, T.; and Yu, G. 2023.
\newblock Executing Your Commands via Motion Diffusion in Latent Space.
\newblock In \emph{Proceedings of the IEEE/CVF Conference on Computer Vision and Pattern Recognition}, 18000--18010.

\bibitem[{Ghosh et~al.(2021)Ghosh, Cheema, Oguz, Theobalt, and Slusallek}]{ghosh2021synthesis}
Ghosh, A.; Cheema, N.; Oguz, C.; Theobalt, C.; and Slusallek, P. 2021.
\newblock Synthesis of compositional animations from textual descriptions.
\newblock In \emph{Proceedings of the IEEE/CVF international conference on computer vision}, 1396--1406.

\bibitem[{Guo et~al.(2025)Guo, Hwang, Wang, and Zhou}]{guo2025snapmogen}
Guo, C.; Hwang, I.; Wang, J.; and Zhou, B. 2025.
\newblock SnapMoGen: Human Motion Generation from Expressive Texts.
\newblock In \emph{The Thirty-ninth Annual Conference on Neural Information Processing Systems}.

\bibitem[{Guo et~al.(2024)Guo, Mu, Javed, Wang, and Cheng}]{guo2024momask}
Guo, C.; Mu, Y.; Javed, M.~G.; Wang, S.; and Cheng, L. 2024.
\newblock {MoMask}: Generative Masked Modeling of 3D Human Motions.
\newblock In \emph{Proceedings of the IEEE/CVF Conference on Computer Vision and Pattern Recognition}, 1900--1910.

\bibitem[{Guo et~al.(2022{\natexlab{a}})Guo, Zou, Zuo, Wang, Ji, Li, and Cheng}]{guo2022HumanML3DT2M}
Guo, C.; Zou, S.; Zuo, X.; Wang, S.; Ji, W.; Li, X.; and Cheng, L. 2022{\natexlab{a}}.
\newblock Generating Diverse and Natural 3D Human Motions From Text.
\newblock In \emph{Proceedings of the IEEE/CVF Conference on Computer Vision and Pattern Recognition}, 5152--5161.

\bibitem[{Guo et~al.(2022{\natexlab{b}})Guo, Zuo, Wang, and Cheng}]{guo2022tm2t}
Guo, C.; Zuo, X.; Wang, S.; and Cheng, L. 2022{\natexlab{b}}.
\newblock {TM2T}: Stochastic and Tokenized Modeling for the Reciprocal Generation of 3D Human Motions and Texts.
\newblock In \emph{European Conference on Computer Vision}, 580--597. Springer.

\bibitem[{He et~al.(2026)He, Tiwari, Zhang, Bora, Birdal, Lenssen, and Pons-Moll}]{he2026molingo}
He, Y.; Tiwari, G.; Zhang, X.; Bora, P.; Birdal, T.; Lenssen, J.~E.; and Pons-Moll, G. 2026.
\newblock MoLingo: Motion-Language Alignment for Text-to-Human Motion Generation.
\newblock In \emph{Proceedings of the IEEE/CVF Conference on Computer Vision and Pattern Recognition}, 38387--38398.

\bibitem[{Jiang et~al.(2023)Jiang, Chen, Liu, Yu, Yu, and Chen}]{jiang2023motiongpt}
Jiang, B.; Chen, X.; Liu, W.; Yu, J.; Yu, G.; and Chen, T. 2023.
\newblock {MotionGPT}: Human Motion as a Foreign Language.
\newblock In \emph{Advances in Neural Information Processing Systems}, volume~36, 20067--20079.

\bibitem[{Jiang et~al.(2024)Jiang, Chen, Zhang, Yin, Li, Yu, and Fan}]{jiang2024motionchain}
Jiang, B.; Chen, X.; Zhang, C.; Yin, F.; Li, Z.; Yu, G.; and Fan, J. 2024.
\newblock {MotionChain}: Conversational Motion Controllers via Multimodal Prompts.
\newblock In \emph{European Conference on Computer Vision}, 54--74. Springer.

\bibitem[{Karunratanakul et~al.(2023)Karunratanakul, Preechakul, Suwajanakorn, and Tang}]{karunratanakul2023gmd}
Karunratanakul, K.; Preechakul, K.; Suwajanakorn, S.; and Tang, S. 2023.
\newblock Guided motion diffusion for controllable human motion synthesis.
\newblock In \emph{2023 IEEE/CVF International Conference on Computer Vision (ICCV)}, 2151--2162. IEEE.

\bibitem[{Leite and Xiao(2025)}]{leite2025hicam2t}
Leite, C.; and Xiao, Y. 2025.
\newblock Hierarchical Motion Captioning Utilizing External Text Data Source.
\newblock \emph{arXiv preprint arXiv:2509.01471}.

\bibitem[{Li et~al.(2026{\natexlab{a}})Li, Lin, Zeng, Kang, Li, and Hu}]{li2026motionhiflow}
Li, H.; Lin, X.; Zeng, L.-A.; Kang, Y.; Li, S.; and Hu, J.-F. 2026{\natexlab{a}}.
\newblock MotionHiFlow: Text-to-motion via hierarchical flow matching.
\newblock In \emph{Proceedings of the IEEE/CVF Conference on Computer Vision and Pattern Recognition}, 9352--9363.

\bibitem[{Li et~al.(2026{\natexlab{b}})Li, Yang, Lei, Fu, Zeng, Hu, Wei, and Zheng}]{li2026irgMotionLLM}
Li, Y.-M.; Yang, Q.; Lei, N.; Fu, S.; Zeng, L.-A.; Hu, J.-F.; Wei, X.; and Zheng, W.-S. 2026{\natexlab{b}}.
\newblock {IRG-MotionLLM}: Interleaving Motion Generation, Assessment and Refinement for Text-to-Motion Generation.
\newblock In \emph{European Conference on Computer Vision}. Springer.

\bibitem[{Li et~al.(2026{\natexlab{c}})Li, An, Tang, Guo, Shugurov, Zhang, Zhao, Sridhar, Tao, and Mittal}]{li2026llamo}
Li, Z.; An, S.; Tang, C.; Guo, C.; Shugurov, I.; Zhang, L.; Zhao, A.; Sridhar, S.; Tao, L.; and Mittal, A. 2026{\natexlab{c}}.
\newblock Llamo: Scaling pretrained language models for unified motion understanding and generation with continuous autoregressive tokens.
\newblock In \emph{Proceedings of the IEEE/CVF Conference on Computer Vision and Pattern Recognition}, 2209--2220.

\bibitem[{Li et~al.(2025)Li, Yuan, He, Qiu, Zhu, Gu, Shen, Dong, Dong, and Yang}]{li2025lamp}
Li, Z.; Yuan, W.; He, Y.; Qiu, L.; Zhu, S.; Gu, X.; Shen, W.; Dong, Y.; Dong, Z.; and Yang, L. 2025.
\newblock LaMP: Language-Motion Pretraining for Motion Generation, Retrieval, and Captioning.
\newblock In Yue, Y.; Garg, A.; Peng, N.; Sha, F.; and Yu, R., eds., \emph{International Conference on Learning Representations}, volume 2025, 84238--84250.

\bibitem[{Liang et~al.(2025)Liang, Shi, Wang, and Yang}]{liang2025drl}
Liang, C.; Shi, Z.; Wang, W.; and Yang, Y. 2025.
\newblock Dual reciprocal learning of language-based human motion understanding and generation.
\newblock In \emph{Proceedings of the IEEE/CVF International Conference on Computer Vision}, 6252--6262.

\bibitem[{Lin(2004)}]{lin2004rouge}
Lin, C.-Y. 2004.
\newblock {ROUGE}: A Package for Automatic Evaluation of Summaries.
\newblock In \emph{Text Summarization Branches Out}, 74--81. Barcelona, Spain: Association for Computational Linguistics.

\bibitem[{Lu et~al.(2026)Lu, Guan, Huang, Li, Li, Kong, Li, Wang, Xu, Luo et~al.}]{lu2026onevl}
Lu, J.; Guan, J.; Huang, Z.; Li, J.; Li, G.; Kong, L.; Li, Y.; Wang, H.; Xu, S.; Luo, Y.; et~al. 2026.
\newblock OneVL: One-Step Latent Reasoning and Planning with Vision-Language Explanation.
\newblock \emph{arXiv preprint arXiv:2604.18486}.

\bibitem[{Lyu et~al.(2025)Lyu, Xu, Yan, Yang, and Deng}]{lyu2025tohl}
Lyu, g.; Xu, C.; Yan, J.; Yang, M.; and Deng, C. 2025.
\newblock Towards Unified Human Motion-Language Understanding via Sparse Interpretable Characterization.
\newblock In Yue, Y.; Garg, A.; Peng, N.; Sha, F.; and Yu, R., eds., \emph{International Conference on Learning Representations}, volume 2025, 15529--15553.

\bibitem[{Meng et~al.(2025)Meng, Xie, Peng, Han, and Jiang}]{meng2025rethinking}
Meng, Z.; Xie, Y.; Peng, X.; Han, Z.; and Jiang, H. 2025.
\newblock Rethinking diffusion for text-driven human motion generation: Redundant representations, evaluation, and masked autoregression.
\newblock In \emph{Proceedings of the Computer Vision and Pattern Recognition Conference}, 27859--27871.

\bibitem[{Ouyang et~al.(2026)Ouyang, Li, Zhang, Wang, Zhang, Zhu, Huang, Han, and Wang}]{ouyang2026motionr1}
Ouyang, R.; Li, H.; Zhang, Z.; Wang, X.; Zhang, Z.; Zhu, Z.; Huang, G.; Han, S.; and Wang, X. 2026.
\newblock {Motion-R1}: Enhancing Motion Generation with Decomposed Chain-of-Thought and {RL} Binding.
\newblock In \emph{International Conference on Learning Representations}.

\bibitem[{Papineni et~al.(2002)Papineni, Roukos, Ward, and Zhu}]{papineni2002bleu}
Papineni, K.; Roukos, S.; Ward, T.; and Zhu, W.-J. 2002.
\newblock Bleu: a method for automatic evaluation of machine translation.
\newblock In \emph{Proceedings of the 40th annual meeting of the Association for Computational Linguistics}, 311--318.

\bibitem[{Petrovich, Black, and Varol(2022)}]{petrovich2022temos}
Petrovich, M.; Black, M.~J.; and Varol, G. 2022.
\newblock Temos: Generating diverse human motions from textual descriptions.
\newblock In \emph{European conference on computer vision}, 480--497. Springer.

\bibitem[{Petrovich, Black, and Varol(2023)}]{petrovich2023tmr}
Petrovich, M.; Black, M.~J.; and Varol, G. 2023.
\newblock TMR: Text-to-motion retrieval using contrastive 3D human motion synthesis.
\newblock In \emph{2023 IEEE/CVF International Conference on Computer Vision (ICCV)}, 9454--9463. IEEE.

\bibitem[{Plappert, Mandery, and Asfour(2016)}]{Plappert2016kitml}
Plappert, M.; Mandery, C.; and Asfour, T. 2016.
\newblock The {KIT} Motion-Language Dataset.
\newblock \emph{Big Data}, 4(4): 236--252.

\bibitem[{Qian et~al.(2025)Qian, Wang, Feng, Xu, Lu, Liu, Sun, Chen, Liu, and Wang}]{qian2025think}
Qian, Y.; Wang, J.; Feng, Y.; Xu, C.; Lu, W.; Liu, Y.; Sun, B.; Chen, Y.; Liu, Y.; and Wang, S. 2025.
\newblock Think Before You Move: Latent Motion Reasoning for Text-to-Motion Generation.
\newblock \emph{arXiv preprint arXiv:2512.24100}.

\bibitem[{Radford et~al.(2021)Radford, Kim, Hallacy, Ramesh, Goh, Agarwal, Sastry, Askell, Mishkin, Clark et~al.}]{radford2021clip}
Radford, A.; Kim, J.~W.; Hallacy, C.; Ramesh, A.; Goh, G.; Agarwal, S.; Sastry, G.; Askell, A.; Mishkin, P.; Clark, J.; et~al. 2021.
\newblock Learning transferable visual models from natural language supervision.
\newblock In \emph{International conference on machine learning}, 8748--8763. PMLR.

\bibitem[{Shao et~al.(2024)Shao, Wang, Zhu, Xu, Song, Bi, Zhang, Zhang, Li, Wu et~al.}]{shao2024deepseekmath}
Shao, Z.; Wang, P.; Zhu, Q.; Xu, R.; Song, J.; Bi, X.; Zhang, H.; Zhang, M.; Li, Y.; Wu, Y.; et~al. 2024.
\newblock Deepseekmath: Pushing the limits of mathematical reasoning in open language models.
\newblock \emph{arXiv preprint arXiv:2402.03300}.

\bibitem[{Tevet et~al.(2023)Tevet, Raab, Gordon, Shafir, Cohen-Or, and Bermano}]{tevet2023mdm}
Tevet, G.; Raab, S.; Gordon, B.; Shafir, Y.; Cohen-Or, D.; and Bermano, A.~H. 2023.
\newblock Human Motion Diffusion Model.
\newblock In \emph{International Conference on Learning Representations}.

\bibitem[{Vedantam, Zitnick, and Parikh(2015)}]{vedantam2015cider}
Vedantam, R.; Zitnick, C.~L.; and Parikh, D. 2015.
\newblock CIDEr: Consensus-based image description evaluation.
\newblock In \emph{2015 IEEE Conference on Computer Vision and Pattern Recognition (CVPR)}, 4566--4575.

\bibitem[{Wang et~al.(2026{\natexlab{a}})Wang, Liu, Lin, Song, Li, and Han}]{Wang2026unimo}
Wang, G.; Liu, K.; Lin, J.; Song, G.; Li, J.; and Han, X. 2026{\natexlab{a}}.
\newblock UniMo: Unified Motion Generation and Understanding with Chain of Thought.
\newblock In \emph{AAAI Conference on Artificial Intelligence}.

\bibitem[{Wang et~al.(2026{\natexlab{b}})Wang, Zhang, Li, and Tang}]{wang2026morl}
Wang, H.; Zhang, Z.; Li, W.; and Tang, H. 2026{\natexlab{b}}.
\newblock MoRL: Reinforced Reasoning for Unified Motion Understanding and Generation.
\newblock \emph{arXiv preprint arXiv:2602.14534}.

\bibitem[{Wang et~al.(2026{\natexlab{c}})Wang, Huang, Zhang, Ouyang, Jiao, Feng, Xu, and Tang}]{wang2026motiongpt2}
Wang, Y.; Huang, D.; Zhang, Y.; Ouyang, W.; Jiao, J.; Feng, X.; Xu, D.; and Tang, S. 2026{\natexlab{c}}.
\newblock {MotionGPT-2}: A General-Purpose Motion-Language Model for Motion Generation and Understanding.
\newblock \emph{IEEE Transactions on Circuits and Systems for Video Technology}.

\bibitem[{Wu et~al.(2025{\natexlab{a}})Wu, Xie, Shen, Kong, Ren, Bai, Qu, and Shen}]{wu2025mgmotionllm}
Wu, B.; Xie, J.; Shen, K.; Kong, Z.; Ren, J.; Bai, R.; Qu, R.; and Shen, L. 2025{\natexlab{a}}.
\newblock Mg-motionllm: A unified framework for motion comprehension and generation across multiple granularities.
\newblock In \emph{Proceedings of the Computer Vision and Pattern Recognition Conference}, 27849--27858.

\bibitem[{Wu et~al.(2025{\natexlab{b}})Wu, Zhao, Wang, Liu, Tai, and Tang}]{wu2025motionagent}
Wu, Q.; Zhao, Y.; Wang, Y.; Liu, X.; Tai, Y.-W.; and Tang, C.-K. 2025{\natexlab{b}}.
\newblock {Motion-Agent}: A Conversational Framework for Human Motion Generation with {LLM}s.
\newblock In \emph{International Conference on Learning Representations}.

\bibitem[{Yang et~al.(2024)Yang, Yang, Zhang, Hui, Zheng, Yu, Li, Liu, Huang, Wei, Lin, Yang, Tu, Zhang, Yang, Yang, Zhou, Lin, Dang, Lu, Bao, Yang, Yu, Li, Xue, Zhang, Zhu, Men, Lin, Li, Xia, Ren, Ren, Fan, Su, Zhang, Wan, Liu, Cui, Zhang, and Qiu}]{qwen2.5}
Yang, A.; Yang, B.; Zhang, B.; Hui, B.; Zheng, B.; Yu, B.; Li, C.; Liu, D.; Huang, F.; Wei, H.; Lin, H.; Yang, J.; Tu, J.; Zhang, J.; Yang, J.; Yang, J.; Zhou, J.; Lin, J.; Dang, K.; Lu, K.; Bao, K.; Yang, K.; Yu, L.; Li, M.; Xue, M.; Zhang, P.; Zhu, Q.; Men, R.; Lin, R.; Li, T.; Xia, T.; Ren, X.; Ren, X.; Fan, Y.; Su, Y.; Zhang, Y.; Wan, Y.; Liu, Y.; Cui, Z.; Zhang, Z.; and Qiu, Z. 2024.
\newblock Qwen2.5 Technical Report.
\newblock \emph{arXiv preprint arXiv:2412.15115}.

\bibitem[{Zhang et~al.(2023)Zhang, Zhang, Cun, Zhang, Zhao, Lu, Shen, and Shan}]{zhang2023t2mgpt}
Zhang, J.; Zhang, Y.; Cun, X.; Zhang, Y.; Zhao, H.; Lu, H.; Shen, X.; and Shan, Y. 2023.
\newblock Generating Human Motion From Textual Descriptions With Discrete Representations.
\newblock In \emph{Proceedings of the IEEE/CVF Conference on Computer Vision and Pattern Recognition}, 14730--14740.

\bibitem[{Zhang et~al.(2024)Zhang, Cai, Pan, Hong, Guo, Yang, and Liu}]{zhang2024motiondiffuse}
Zhang, M.; Cai, Z.; Pan, L.; Hong, F.; Guo, X.; Yang, L.; and Liu, Z. 2024.
\newblock {MotionDiffuse}: Text-Driven Human Motion Generation with Diffusion Model.
\newblock \emph{IEEE Transactions on Pattern Analysis and Machine Intelligence}, 46(6): 4115--4128.

\bibitem[{Zhang et~al.(2020)Zhang, Kishore, Wu, Weinberger, and Artzi}]{zhang2020bertscore}
Zhang, T.; Kishore, V.; Wu, F.; Weinberger, K.~Q.; and Artzi, Y. 2020.
\newblock BERTScore: Evaluating Text Generation with BERT.
\newblock In \emph{International Conference on Learning Representations}.

\bibitem[{Zhang et~al.(2026)Zhang, Liu, Ploetz, and Xiao}]{zhang2026smd}
Zhang, Y.; Liu, Z.; Ploetz, T.; and Xiao, Y. 2026.
\newblock Encoder-Free Human Motion Understanding via Structured Motion Descriptions.
\newblock \emph{arXiv preprint arXiv:2604.21668}.

\bibitem[{Zhou, Wan, and Wang(2024)}]{zhou2024avatargpt}
Zhou, Z.; Wan, Y.; and Wang, B. 2024.
\newblock Avatargpt: All-in-one framework for motion understanding planning generation and beyond.
\newblock In \emph{Proceedings of the IEEE/CVF Conference on Computer Vision and Pattern Recognition}, 1357--1366.

\bibitem[{Zhu et~al.(2026)Zhu, Jiang, Wang, Tang, Chen, Luo, Zheng, and Chen}]{zhu2026motiongpt3}
Zhu, B.; Jiang, B.; Wang, S.; Tang, S.; Chen, T.; Luo, L.; Zheng, Y.; and Chen, X. 2026.
\newblock Motion{GPT}3: Human Motion as a Second Modality.
\newblock In \emph{The Fourteenth International Conference on Learning Representations}.

\end{thebibliography}

\clearpage

\appendix
\twocolumn[
    {\centering
    \LARGE\bfseries
    MIRROR: Motion-Internalized Reasoning with Reciprocal On-Policy Reinforcement for Unified Motion Generation and Understanding\par
    \vspace{0.5em}
    \Large Supplementary Material\par}
    \vspace{3.5em}
]

\begin{figure*}[t]
    \centering
    \includegraphics[width=0.9\linewidth]{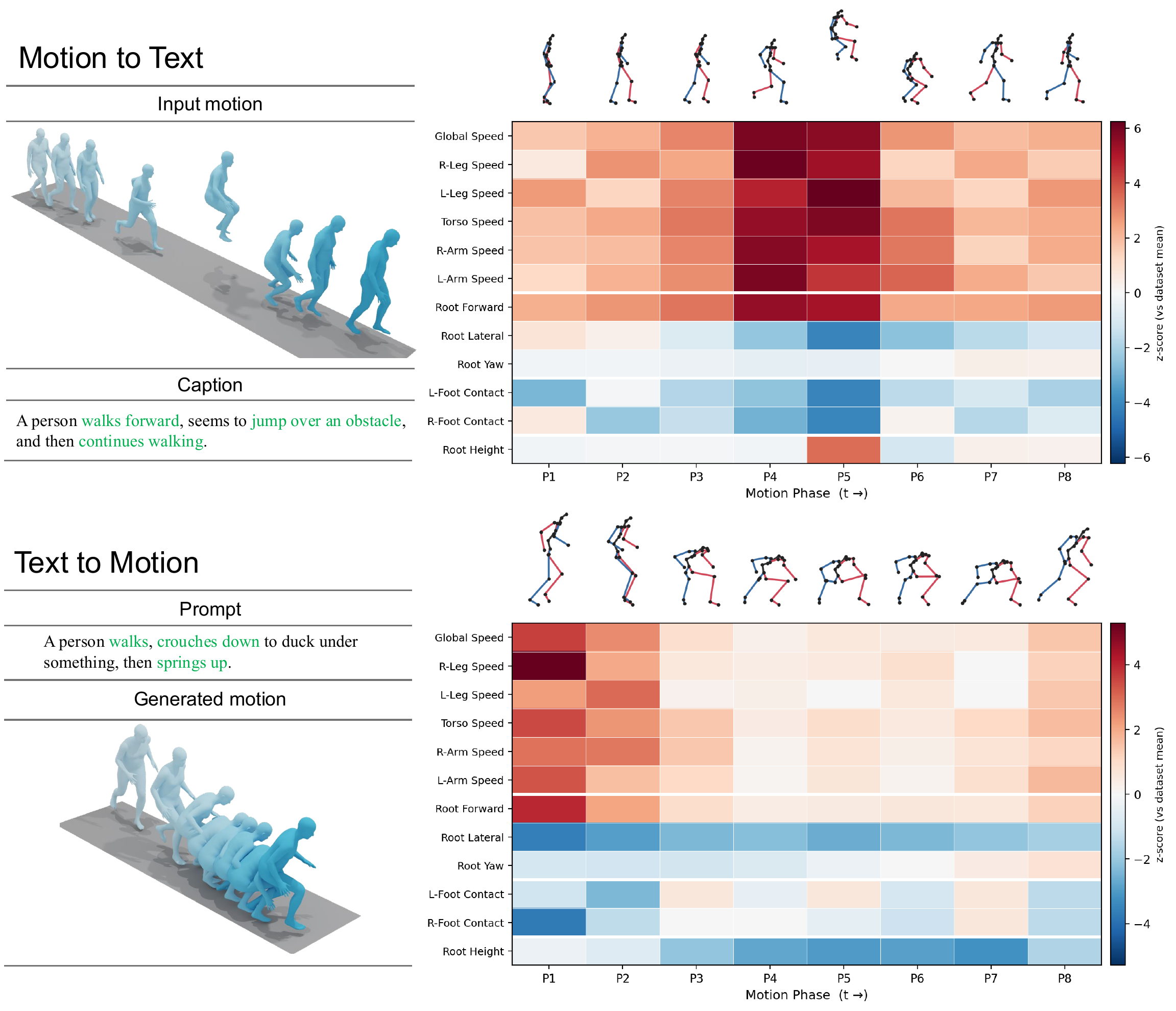}
    \vspace{-5pt}
    \caption{Visualization of motion signatures predicted from the kinematic latent states for M2T and T2M examples. The decoded signatures reveal interpretable phase-wise changes in motion dynamics across different action stages.}
\label{fig:signature}
\end{figure*}

\section{Additional Implementation Details}
\label{sec:supp_impl}

\subsection{MIR Details}
\label{sec:supp_latent}

\subsubsection{Latent Tokens.}
The semantic latent block contains \texttt{<|start-latent|>}, eight \texttt{<|latent|>} markers, and \texttt{<|end-latent|>}; the kinematic block is constructed using \texttt{<|start-latent-motion|>}, eight \texttt{<|latent-motion|>}, \texttt{<|end-latent-motion|>}. The semantic block precedes the kinematic block before the final response. 
We retain the original Qwen tokenizer without introducing new vocabulary entries.
All latent markers are excluded from the next-token prediction loss, and their final-layer hidden states are extracted from the same backbone forward pass.

\subsubsection{Auxiliary Blocks.}
The semantic auxiliary decoder is initialized from Qwen2.5-3B-Instruct~\cite{qwen2.5} and reconstructs the textual reasoning trace. Its latent states are transformed by a two-layer projector with GELU activation. The kinematic branch uses a projector of the same form and a two-layer MLP that independently predicts the signature of each temporal segment.

\subsubsection{Prompt Templates.}
The complete T2M and M2T prompt templates are provided in Tab.~\ref{tab:prompt_templates}. In both tasks, the assistant response is prefixed with the semantic and kinematic latent blocks, followed by the motion or textual answer.

\subsection{Motion Signature Details}
\label{sec:supp_signature}

Given a HumanML3D motion sequence, we uniformly divide it into $K=8$ temporal segments. For the $k$-th segment, we define the 12-dimensional motion signature as
\[
\mathbf{s}_k=
\left[
\mathbf{v}^{\mathrm{part}}_k,\,
\omega^{\mathrm{yaw}}_k,\,
v^{\mathrm{fwd}}_k,\,
v^{\mathrm{lat}}_k,\,
\mathbf{c}^{\mathrm{foot}}_k,\,
h^{\mathrm{root}}_k,\,
v^{\mathrm{body}}_k
\right]\in\mathbb{R}^{12},
\]
where each component is defined as follows:

\begin{itemize}
    \item \textbf{Body-part speeds}
    $\mathbf{v}^{\mathrm{part}}_k\in\mathbb{R}^{5}$:
    the segment-wise mean joint speeds of the right leg, left leg, torso and head, right arm, and left arm, respectively.

    \item \textbf{Root yaw velocity}
    $\omega^{\mathrm{yaw}}_k\in\mathbb{R}$:
    the mean signed angular velocity of the root around the vertical axis, preserving the turning direction.

    \item \textbf{Forward root velocity}
    $v^{\mathrm{fwd}}_k\in\mathbb{R}$:
    the mean signed forward velocity in the local root coordinate system, distinguishing forward and backward movement.

    \item \textbf{Lateral root velocity}
    $v^{\mathrm{lat}}_k\in\mathbb{R}$:
    the mean signed lateral velocity in the local root coordinate system, preserving the direction of sideways movement.

    \item \textbf{Foot-contact ratios}
    $\mathbf{c}^{\mathrm{foot}}_k\in\mathbb{R}^{2}$:
    the proportions of frames in which the left and right feet are in contact with the ground. A foot is considered in contact when either its heel or toe contact label is active.

    \item \textbf{Root height}
    $h^{\mathrm{root}}_k\in\mathbb{R}$:
    the mean vertical root position, reflecting changes in body elevation.

    \item \textbf{Whole-body speed}
    $v^{\mathrm{body}}_k\in\mathbb{R}$:
    the mean speed across all body joints, representing the overall motion intensity.
\end{itemize}

All components are aggregated using segment-wise means to avoid dependence on motion duration. We apply $\log(1+x)$ to $\mathbf{v}^{\mathrm{part}}_k$ and $v^{\mathrm{body}}_k$, and apply the signed logarithmic transform $\operatorname{sign}(x)\log(1+|x|)$ to $v^{\mathrm{fwd}}_k$. Each signature dimension is subsequently standardized using statistics computed over the HumanML3D training set.

\subsection{ROR Reward Formulation}
Let $\mathbf{x}$ and $\mathbf{m}$ denote the paired reference caption and motion, respectively. We use $\widehat{\mathbf{m}}$ for a motion generated from $\mathbf{x}$, $\widehat{\mathbf{x}}$ for a caption generated from $\mathbf{m}$. 
Moreover, $E_t$ and $E_m$ denote the frozen text and motion encoders of the HumanML3D evaluator, while $E_{\mathrm{clip}}$ denotes the frozen CLIP text encoder~\cite{radford2021clip}.

\subsubsection{T2M Rewards.}

For a T2M rollout, the final reward is
\begin{equation}
r_{\mathrm{T2M}}
=
r_{\mathrm{fmt}}^{\mathrm{T2M}}
+1.5r_{\mathrm{align}}
+0.5r_{\mathrm{gt}}
+r_{\mathrm{rec}}^{\mathrm{T2M}}
+0.3r_{\mathrm{phy}}.
\end{equation}
Its individual components are defined as follows:
\begin{itemize}
    \item \textbf{Format reward.}
    We assign a binary reward $r_{\mathrm{fmt}}^{\mathrm{T2M}}$ according to whether the generated response contains a valid sequence of motion tokens.

    \item \textbf{Text--motion alignment reward.}
    We measure the semantic correspondence between the generated motion and the source caption in the frozen HumanML3D~\cite{guo2022HumanML3DT2M} embedding space:
    \begin{equation}
    r_{\mathrm{align}}
    =
    \cos\!\left(E_m(\widehat{\mathbf{m}}),E_t(\mathbf{x})\right).
    \end{equation}

    \item \textbf{Ground-truth motion similarity reward.}
    We compare the generated motion with the reference motion:
    \begin{equation}
    r_{\mathrm{gt}}
    =
    \cos\!\left(E_m(\widehat{\mathbf{m}}),E_m(\mathbf{m})\right).
    \end{equation}
    This term encourages the generated motion to remain close to the reference motion in the evaluator embedding space.

    \item \textbf{T2M reciprocal reward.}
    The generated motion is passed through the M2T direction of the current policy to obtain a recovered caption $\widetilde{\mathbf{x}}$. We then evaluate its semantic consistency with the source caption using $r_{\mathrm{rec}}^{\mathrm{T2M}}$.

    \item \textbf{Physical regularization reward.}
    We use $r_{\mathrm{phy}}$ to penalize foot sliding and abnormal jerk. Foot sliding is measured from horizontal foot displacement during contact frames and normalized by the 95th percentile of real contact-conditioned foot velocity. Jerk is computed from third-order differences of global joint positions, with only values above the 99th percentile of real-motion jerk penalized. Both terms are normalized and clipped, yielding a penalty-only reward that suppresses artifacts without favoring static motions.
\end{itemize}

\begin{figure*}[t]
    \centering
    \includegraphics[width=1.0\linewidth]{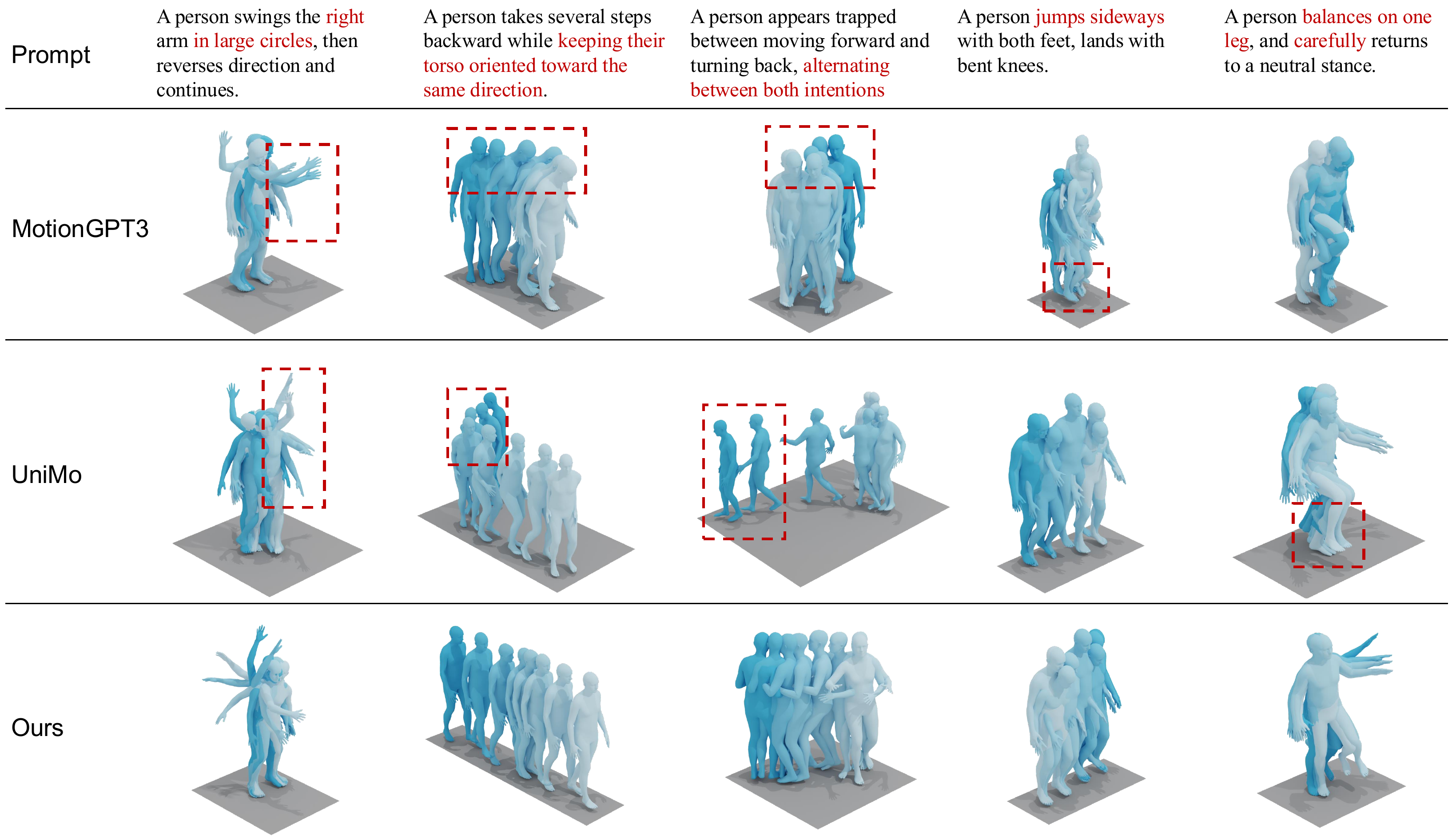}
    \caption{Additional qualitative T2M comparisons with the unified models MotionGPT3~\cite{zhu2026motiongpt3} and UniMo~\cite{Wang2026unimo}. Mesh colors progress from light to dark over time. MIRROR more faithfully captures directional changes and multi-stage action sequences, while generating more natural and expressive motions.}
    
\label{fig:t2m_supp}
\end{figure*}

\subsubsection{M2T Rewards.}
For an M2T rollout, the final reward is
\begin{equation}
r_{\mathrm{M2T}}
=
r_{\mathrm{fmt}}^{\mathrm{M2T}} + 0.5r_{\mathrm{lex}}
+r_{\mathrm{sem}}
+0.5r_{\mathrm{rec}}^{\mathrm{M2T}}.
\end{equation}
Its individual components are defined as follows:
\begin{itemize}
    \item \textbf{Format reward.}
    We assign a binary reward $r_{\mathrm{fmt}}^{\mathrm{M2T}}$ according to whether the generated caption follows the required answer format.

    \item \textbf{Lexical reward.}
    We evaluate lexical agreement using the ROUGE-L F1 score:
    \begin{equation}
    r_{\mathrm{lex}}
    =
    \operatorname{ROUGE\text{-}L}_{\mathrm{F1}}
    \left(\widehat{\mathbf{x}},\mathbf{x}\right).
    \end{equation}

    \item \textbf{Semantic similarity reward.}
    We measure the semantic similarity between the generated and reference captions using CLIP:
    \begin{equation}
    r_{\mathrm{sem}}
    =
    \cos\!\left(
    E_{\mathrm{clip}}(\widehat{\mathbf{x}}),
    E_{\mathrm{clip}}(\mathbf{x})
    \right).
    \end{equation}

    \item \textbf{M2T reciprocal reward.}
    The generated caption is passed through the T2M direction of the current policy to obtain a reconstructed motion $\widetilde{\mathbf{m}}$. Its consistency with the source pair is evaluated using $r_{\mathrm{rec}}^{\mathrm{M2T}}$. We set the signature reward weight $\lambda_{\mathrm{sig}}=0.4$. $r_{\mathrm{sig}}$ is normalized using training-set statistics and clipped to $[-1,0]$.
\end{itemize}

\subsection{Training Details}
\label{sec:supp_stage_training}

In Stage 1, we freeze the backbone and jointly train the semantic and kinematic projectors and auxiliary decoders. We set $\lambda_{\mathrm{sem}}=1.0$ and define the kinematic objective as $\mathcal{L}_{\mathrm{rec}}+0.5\mathcal{L}_{\mathrm{var}}$, whose overall weight is linearly increased from $0.1$ to $1.0$ over the first 1,000 optimization steps.

In Stage 2, we unfreeze all components and jointly optimize the backbone, projectors, and auxiliary decoders. The objective combines the autoregressive T2M and M2T task loss with the two auxiliary losses, using $\lambda_{\mathrm{sem}}=\lambda_{\mathrm{kin}}=1.0$ and $\lambda_{\mathrm{var}}=0.5$. The task loss is applied only to the final motion or textual response, excluding all latent positions. Stages 1 and 2 use AdamW with cosine annealing.

In Stage 3, we optimize the shared policy with GRPO using AdamW with $\beta_1=0.9$, $\beta_2=0.99$, and a weight decay of $0.1$. We set the clipping coefficient to $0.2$, the maximum gradient norm to $0.1$, and use a per-device batch size of 8 with two gradient-accumulation steps. The maximum completion length is 400 tokens, and training is performed in \texttt{bf16}. Reverse-task rollouts use greedy decoding and are accelerated with colocated vLLM using a tensor-parallel size of 1 and a GPU memory utilization ratio of 0.2.
All three stages are trained on $4\times$ NVIDIA H20 GPUs. Stages 1, 2, and 3 take 0.5, 7.8, and 14.1 hours, with peak memory usages of 23.1, 77.5, and 68.7 GB per GPU, respectively.

\subsection{Evaluation Details}
\label{sec:supp_evaluation}

\subsubsection{T2M Metrics.}
R-Precision measures text--motion retrieval accuracy in a pretrained joint embedding space and reports the proportion of samples for which the paired caption is ranked within the top 1, 2, or 3 candidates. MM-Dist computes the average distance between paired text and motion embeddings, reflecting semantic alignment. FID measures the distributional discrepancy between generated and real motions in the motion-feature space. Diversity evaluates the average pairwise distance among motions generated from different captions, while Multimodality measures the variation among multiple motions generated from the same caption. Higher is better for R-Precision and Multimodality, while lower is better for FID and MM-Dist, and Diversity is better when closer to that of real motions. We repeat the evaluation 20 times and report the mean with a 95\% confidence interval.

\subsubsection{M2T Metrics.}
BLEU measures $n$-gram precision between the generated and reference captions, and we report BLEU@1 and BLEU@4. ROUGE-L evaluates sequence-level overlap based on the longest common subsequence. CIDEr~\cite{vedantam2015cider} measures consensus with the reference captions using TF--IDF-weighted $n$-gram similarity, while BERTScore evaluates semantic similarity through contextual token embeddings. Higher values indicate better performance for all M2T metrics. Following MotionGPT~\cite{jiang2023motiongpt}, all metrics are computed directly against the original HumanML3D captions without lemmatization or additional text normalization.

\subsubsection{Inference Efficiency.}
In Tab.~\ref{tab:inference_efficiency}, we measure inference latency with a batch size of 1 using \texttt{bf16} precision on a single NVIDIA H20. Peak memory is {6.06} GB for UniMo and {6.07} GB for MIRROR for both tasks.

\section{Additional Experimental Analysis}

\subsection{Motion Signature Visualization}
Fig.~\ref{fig:signature} visualizes the phase-wise motion signatures predicted by our kinematic auxiliary decoder from the kinematic latent states. Each signature is represented as a $12\times8$ heatmap, where rows denote the 12 signature dimensions and columns correspond to the $K{=}8$ temporal phases. Each dimension is standardized using training-set statistics and displayed with a zero-centered diverging colormap. In the top example, the predicted signature reflects the transition from forward walking to jumping through increased root forward velocity and body speed, reduced foot contact, and elevated root height around the jump phase. In the bottom example, the sustained decrease in predicted root height captures the crouching phase, followed by recovery as the character rises. These results show that the kinematic latents preserve structured information about the temporal evolution of motion, including changes in locomotion intensity, foot support, and body elevation, which the auxiliary decoder can explicitly recover as coherent phase-wise signatures.

\subsection{Independent Evaluation with TMR}
\label{sec:tmr_evaluation}

To verify that our gains generalize beyond the evaluator used for reward computation, we further evaluate T2M performance on HumanML3D using the independent TMR-263 evaluator~\cite{petrovich2023tmr}.
As shown in Tab.~\ref{tab:tmr_evaluation}, MIRROR achieves the highest R-Precision and Multimodality among the compared methods.
The consistent gains in alignment suggest that ROR improves text--motion correspondence beyond the training evaluator.
Compared with MIRROR (SFT), ROR improves R-Top1 from 0.677 to 0.763, while FID slightly increases from 0.023 to 0.026.
This is consistent with the slight increase in FID observed after ROR under the standard HumanML3D evaluation.

\begin{table}[t]
\centering
\setlength{\tabcolsep}{6pt}
\renewcommand{\arraystretch}{1.08}
\resizebox{\linewidth}{!}{
\begin{tabular}{lccccc}
    \toprule
    \textbf{Methods} & \textbf{R-Top1} $\uparrow$ & \textbf{R-Top2} $\uparrow$ & \textbf{R-Top3} $\uparrow$ & \textbf{FID} $\downarrow$ & \textbf{Multimodality} $\uparrow$ \\
    \midrule
    MotionGPT3~\cite{zhu2026motiongpt3} & \underline{0.758} & \underline{0.873} & \underline{0.915} & \textbf{0.021} & 20.821 \\
    UniMo~\cite{Wang2026unimo} & 0.696 & 0.840 & 0.903 & 0.034 & 26.290 \\
    MIRROR (SFT) & 0.677 & 0.813 & 0.864 & \underline{0.023} & \underline{33.270} \\
    \textbf{MIRROR (Ours)} & \textbf{0.763} & \textbf{0.893} & \textbf{0.923} & 0.026 & \textbf{36.160} \\
    \bottomrule
\end{tabular}
}
\caption{T2M evaluation on HumanML3D using the independent TMR-263 evaluator~\cite{petrovich2023tmr}.}
\label{tab:tmr_evaluation}
\end{table}

\begin{table}[t]
\centering
\small
\setlength{\tabcolsep}{5pt}
\begin{tabular}{lcc}
\toprule
\textbf{Motion Source}
& \textbf{Foot Skating} $\downarrow$
& \textbf{Avg.\ Jerk} $\downarrow$ \\
\midrule
Real motion (GT)             & 2.25 & 23.05  \\
\midrule
UniMo              & 7.94 & 72.52 \\
Ours \textit{w/o phys. reward}              & 7.92 & 71.04 \\
Ours (MIRROR)              & \textbf{7.16} & \textbf{68.17} \\
\bottomrule
\end{tabular}
\caption{Physical plausibility comparison on HumanML3D. Foot Skating is reported as a percentage, and Average Jerk in $\mathrm{m/s^3}$. Lower values indicate better physical quality.}
\label{tab:phys}
\end{table}

\subsection{Physical Plausibility Evaluation}
\label{sec:supp_physical}

We evaluate the physical plausibility of generated motions using Foot Skating Ratio and Average Jerk.

\paragraph{Foot skating.}
Following GMD~\cite{karunratanakul2023gmd}, we define foot skating as horizontal foot displacement exceeding $2.5$\,cm between consecutive frames while the foot remains within $5$\,cm of the ground. The Foot Skating Ratio is the proportion of frame intervals satisfying this condition. Lower values indicate fewer foot-sliding artifacts.

\paragraph{Average jerk.}
We evaluate temporal smoothness using joint jerk, approximated by the third-order backward difference
\begin{equation}
\mathbf{j}_{t,j}
=
\frac{
\mathbf{p}_{t,j}
-3\mathbf{p}_{t-1,j}
+3\mathbf{p}_{t-2,j}
-\mathbf{p}_{t-3,j}
}{
\Delta t^3
},
\quad
\Delta t=0.05\,\mathrm{s}.
\end{equation}
Average Jerk is computed by averaging $\lVert\mathbf{j}_{t,j}\rVert_2$ over all joints and valid frames within each motion in the test set. Lower values indicate smoother motion.

\subsubsection{Results.}
As shown in Tab.~\ref{tab:phys}, MIRROR achieves the lowest Foot Skating and Average Jerk among all learned methods. Since VQ reconstruction itself introduces additional jerk, we report the reconstructed ground truth as the smoothness reference. Compared with the variant without the physical regularization reward $r_{\mathrm{phy}}$, MIRROR reduces Foot Skating from $7.92\%$ to $7.16\%$ and Average Jerk from $71.04$ to $68.17\,\mathrm{m/s^3}$, while also outperforming UniMo on both metrics. These consistent improvements demonstrate that the physical reward effectively enhances foot--ground contact and temporal smoothness, leading to more physically plausible motions.

\begin{table}[t]
\centering
\setlength{\tabcolsep}{6pt}
\renewcommand{\arraystretch}{1.08}
\resizebox{\linewidth}{!}{
\begin{tabular}{lccccc}
    \toprule
    \textbf{Methods} & \textbf{R-Top1} $\uparrow$ & \textbf{R-Top3} $\uparrow$ & \textbf{FID} $\downarrow$ & \textbf{MM-Dist} $\downarrow$ & \textbf{Diversity} $\rightarrow$ \\
    \midrule
    Motion-R1~\cite{ouyang2026motionr1} & 0.431 & 0.761 & \underline{0.287} & 3.196 & 10.875 \\
    IRG-MotionLLM~\cite{li2026irgMotionLLM} & \underline{0.445} & \underline{0.781} & 0.432 & \underline{2.740} & \textbf{11.115} \\
    MIRROR (SFT) & 0.388 & 0.693 & 0.535 & 3.324 & \underline{11.169} \\
    \textbf{MIRROR (Ours)} & \textbf{0.448} & \textbf{0.796} & \textbf{0.273} & \textbf{2.554} & 10.968 \\
    \bottomrule
\end{tabular}
}
\caption{T2M comparison on KIT-ML. For Diversity, values closer to the ground-truth value of 11.080 are better.}
\label{tab:kitml_t2m}
\end{table}

\begin{table}[t]
\centering
\setlength{\tabcolsep}{6pt}
\renewcommand{\arraystretch}{1.08}
\resizebox{\linewidth}{!}{
\begin{tabular}{lccccc}
    \toprule
    \textbf{Methods} & \textbf{BLEU@1} $\uparrow$ & \textbf{BLEU@4} $\uparrow$ & \textbf{ROUGE-L} $\uparrow$ & \textbf{CIDEr} $\uparrow$ & \textbf{BERTScore} $\uparrow$ \\
    \midrule
    TM2T~\cite{guo2022tm2t} & 35.10 & 6.20 & 28.70 & 28.90 & 30.40 \\
    ToHL~\cite{lyu2025tohl} & 43.40 & 8.90 & 35.20 & \underline{65.30} & 31.20 \\
    MIRROR (SFT) & \underline{46.79} & \underline{14.07} & \underline{45.84} & 47.73 & \underline{51.00} \\
    \textbf{MIRROR (Ours)} & \textbf{54.19} & \textbf{21.76} & \textbf{56.48} & \textbf{70.45} & \textbf{59.49} \\
    \bottomrule
\end{tabular}
}
\caption{M2T comparison on KIT-ML. Higher values indicate better performance for all metrics.}
\label{tab:kitml_m2t}
\end{table}

\subsection{Additional Evaluation on KIT-ML}
\label{sec:kitml_evaluation}

We train and evaluate MIRROR on the KIT-ML~\cite{Plappert2016kitml} dataset for both T2M and M2T.
As shown in Tab.~\ref{tab:kitml_t2m}, MIRROR achieves the best R-Precision, FID, and MM-Dist among the compared methods, indicating improvements in both text--motion alignment and generation quality.
Compared with MIRROR (SFT), ROR increases R-Top1 from 0.388 to 0.448 and reduces FID from 0.535 to 0.273.
Unlike the slight FID increase on HumanML3D, both alignment and distributional fidelity improve on KIT-ML.
For M2T, MIRROR outperforms the compared methods across all metrics in Tab.~\ref{tab:kitml_m2t}.
ROR improves BLEU@4 from 14.07 to 21.76 and CIDEr from 47.73 to 70.45, alongside gains in ROUGE-L and BERTScore.
These improvements indicate better agreement with reference captions in both wording and semantics.
Together, the results support the effectiveness of reciprocal optimization for generation and understanding beyond HumanML3D.

\subsection{Human User Study}
\label{sec:user_study}

We conduct a user study with 19 participants on 25 AI-generated T2M prompts and 25 M2T test motions.
Participants rank MotionGPT3, UniMo, MIRROR (SFT), and MIRROR for each criterion, from 1 (best) to 4 (worst).
For T2M, \textit{alignment} measures adherence to the prompt, while \textit{naturalness} assesses motion smoothness and physical plausibility.
For M2T, \textit{alignment} measures caption accuracy, while \textit{detail and completeness} assesses coverage of specific movements and the full action sequence.

As shown in Tab.~\ref{tab:user_study}, MIRROR achieves the best mean rank across all four criteria.
The improvements over MIRROR (SFT) indicate that ROR benefits both motion fidelity and caption quality, consistent with the quantitative results.

\begin{table}[t]
\centering
\setlength{\tabcolsep}{6pt}
\renewcommand{\arraystretch}{1.08}
\resizebox{\linewidth}{!}{
\begin{tabular}{lcccc}
    \toprule
    \multirow{2}{*}{\textbf{Methods}} & \multicolumn{2}{c}{\textbf{T2M}} & \multicolumn{2}{c}{\textbf{M2T}} \\
    \cmidrule(lr){2-3} \cmidrule(l){4-5}
    & \textbf{Alignment} $\downarrow$ & \textbf{Naturalness} $\downarrow$ & \textbf{Alignment} $\downarrow$ & \textbf{Detail \& Completeness} $\downarrow$ \\
    \midrule
    MotionGPT3 & \underline{2.3} & 2.7 & 3.0 & 2.9 \\
    UniMo & 2.5 & 2.8 & \underline{2.6} & 2.8 \\
    MIRROR (SFT) & 3.3 & \underline{2.5} & 2.8 & \underline{2.5} \\
    \textbf{MIRROR (Ours)} & \textbf{1.9} & \textbf{2.0} & \textbf{1.6} & \textbf{1.8} \\
    \bottomrule
\end{tabular}
}
\caption{Human evaluation with 19 participants on 25 T2M prompts and 25 M2T motions. We report mean ranks, where 1 is best and 4 is worst.}
\label{tab:user_study}
\end{table}

\subsection{Sensitivity to Kinematic Latent Count}
\label{sec:kinematic_latent_count}

We compare kinematic latent counts $K_k=4,8,16$ on HumanML3D.
All variants are evaluated after supervised fine-tuning, without ROR.
As shown in Tab.~\ref{tab:kinematic_latent_count}, $K_k=8$ achieves the best R-Top1 and MM-Dist for T2M and the best results across all reported M2T metrics.
Although $K_k=4$ yields a slightly lower FID, it performs worse on alignment and captioning.
The larger drops in M2T suggest that motion understanding is more sensitive to the kinematic latent count.
Increasing $K_k$ to 16 also degrades both tasks.
These results support our default choice of $K_k=8$.

\begin{table}[t]
\centering
\setlength{\tabcolsep}{6pt}
\renewcommand{\arraystretch}{1.08}
\resizebox{\linewidth}{!}{
\begin{tabular}{ccccccc}
    \toprule
    \multirow{2}{*}{$K_k$} & \multicolumn{3}{c}{\textbf{T2M}} & \multicolumn{3}{c}{\textbf{M2T}} \\
    \cmidrule(lr){2-4} \cmidrule(l){5-7}
    & \textbf{R-Top1} $\uparrow$ & \textbf{MM-Dist} $\downarrow$ & \textbf{FID} $\downarrow$ & \textbf{BLEU@1} $\uparrow$ & \textbf{CIDEr} $\uparrow$ & \textbf{BERTScore} $\uparrow$ \\
    \midrule
    4 & 0.490 & \underline{3.161} & \textbf{0.161} & 52.21 & 38.23 & 46.37 \\
    8 & \textbf{0.495} & \textbf{3.085} & \underline{0.163} & \textbf{60.34} & \textbf{44.62} & \textbf{53.71} \\
    16 & \underline{0.492} & 3.169 & 0.170 & \underline{52.78} & \underline{39.18} & \underline{46.64} \\
    \bottomrule
\end{tabular}
}
\caption{Sensitivity to the kinematic latent count $K_k$ on HumanML3D. All results are obtained after supervised fine-tuning without ROR.}
\label{tab:kinematic_latent_count}
\end{table}

\subsection{Additional T2M Visualization}
Fig.~\ref{fig:t2m_supp} presents additional comparisons on motions involving directional constraints and multiple temporal phases. The prompts are manually written in-the-wild descriptions. In the first example, MIRROR captures the large circular arm swing and its subsequent reversal, whereas the baselines produce less complete arm trajectories. For backward walking, MIRROR translates backward while maintaining a consistent torso orientation. It also better represents the alternation between moving forward and turning back, rather than reducing the motion to a single directional trajectory. In the final two examples, MIRROR produces a clear lateral two-foot jump followed by a bent-knee landing and captures both the one-leg balancing phase and the return to a neutral stance. These results further demonstrate its ability to preserve fine-grained directional cues, action transitions, and terminal poses.

\subsection{Additional M2T Visualization}
\begin{figure*}[t]
    \centering
    \includegraphics[width=1.0\linewidth]{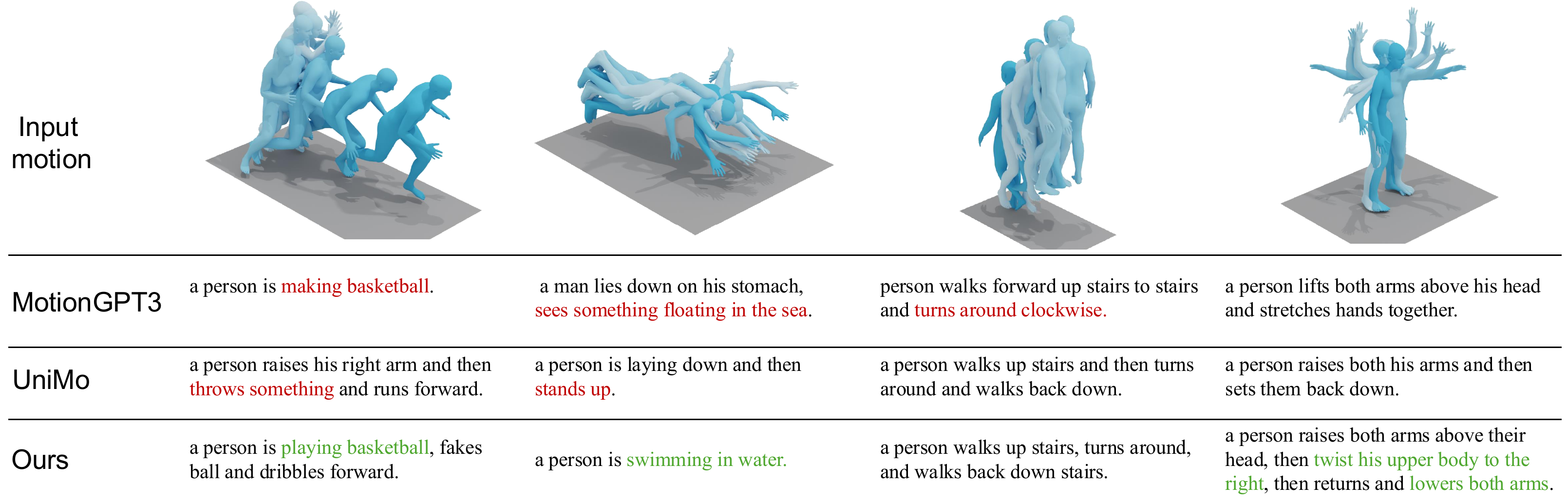}
    \caption{Additional qualitative M2T results. Compared with MotionGPT3 and UniMo, MIRROR produces more precise and comprehensive descriptions, capturing complete action progression and recognizing challenging motion patterns.}
    \label{fig:m2t_supp}
\end{figure*}

Fig.~\ref{fig:m2t_supp} presents additional comparisons of motions that require recognition of action type and temporal structure. In the first example, MotionGPT3 produces an imprecise basketball description, while UniMo mistakes the motion for throwing and running; MIRROR correctly identifies the feint and forward dribbling. In the second, the baselines misinterpret the prone body movement as lying down, standing up, or observing something, whereas MIRROR recognizes the swimming action. For the stair-climbing sequence, both UniMo and MIRROR recover the main action order, while MotionGPT3 omits the descent and introduces an unsupported turning direction. In the final example, only MIRROR captures the complete sequence of raising both arms, twisting the upper body to the right, returning, and lowering the arms. These results demonstrate that MIRROR produces more precise and comprehensive captions, even for complex and atypical motion patterns.

\section{Discussion}
\label{sec:discussion}

\subsection{Limitations}
MIRROR uses uniform temporal segments for kinematic supervision.
These segments may not align with action boundaries, and segment-wise averaging can obscure brief movements.
Adaptive segmentation could better capture action transitions, particularly in long sequences with many sub-actions.
Moreover, our current formulation focuses on single-person motion without explicitly modeling objects, scene geometry, or interactions between people.
Extending MIRROR to these settings requires richer contextual representations and interaction constraints.

\subsection{Ethical Considerations}
MIRROR can support animation and motion annotation, but may inherit biases from its training data and pretrained language model.
Applications involving personal motion data should respect individual consent and privacy.
To reduce potential misuse, synthetic motions should be clearly labeled, and generated captions should be reviewed when used to interpret real individuals' behavior.

\newcolumntype{Y}{>{\raggedright\arraybackslash}X}
\begin{table*}[t]
    \centering
    \small
    \setlength{\tabcolsep}{6pt}
    \renewcommand{\arraystretch}{1.15}
    
    \begin{tabularx}{\textwidth}{@{}p{0.12\textwidth}Y@{}}
    \toprule
    \textbf{Message} & \textbf{Template} \\
    \midrule
    
    \multicolumn{2}{@{}l}{\textbf{Text-to-motion generation (T2M)}} \\
    \addlinespace[2pt]
    
    System &
    \begin{minipage}[t]{\linewidth}
    \ttfamily\footnotesize
    <|im\_start|>system\par
    You are an assistant who helps users generate 3D human motion representations.\par
    \medskip
    \#\#\# Instruction:\par
    The users will describe a motion, your job is to generate a motion matching the following input human motion description. Output motion in <Motion>...</Motion> tags.<|im\_end|>
    \end{minipage}
    \\[3pt]
    
    User &
    \begin{minipage}[t]{\linewidth}
    \ttfamily\footnotesize
    <|im\_start|>user\par
    \#\#\# Input:\par
    \{caption\}<|im\_end|>
    \end{minipage}
    \\[3pt]
    
    Assistant &
    \begin{minipage}[t]{\linewidth}
    \ttfamily\footnotesize
    <|im\_start|>assistant\par
    <|start-latent|><|latent|>$\times 8$<|end-latent|>\par
    <|start-latent-motion|><|latent-motion|>$\times 8$<|end-latent-motion|>\par
    <Motion>...</Motion><|im\_end|>
    \end{minipage}
    \\
    
    \midrule
    
    \multicolumn{2}{@{}l}{\textbf{Motion-to-text understanding (M2T)}} \\
    \addlinespace[2pt]
    
    System &
    \begin{minipage}[t]{\linewidth}
    \ttfamily\footnotesize
    <|im\_start|>system\par
    You are an assistant who helps users understand 3D human motion representations.\par
    \medskip
    \#\#\# Instruction:\par
    The users will provide the 3D human motion representations in <Motion>...</Motion> tags, your job is to generate the description matching the input motion. Output the description in <Answer>...</Answer> tags.<|im\_end|>
    \end{minipage}
    \\[3pt]
    
    User &
    \begin{minipage}[t]{\linewidth}
    \ttfamily\footnotesize
    <|im\_start|>user\par
    \#\#\# Input:\par
    <Motion>\{motion tokens\}</Motion><|im\_end|>
    \end{minipage}
    \\[3pt]
    
    Assistant &
    \begin{minipage}[t]{\linewidth}
    \ttfamily\footnotesize
    <|im\_start|>assistant\par
    <|start-latent|><|latent|>$\times 8$<|end-latent|>\par
    <|start-latent-motion|><|latent-motion|>$\times 8$<|end-latent-motion|>\par
    <Answer>...</Answer><|im\_end|>
    \end{minipage}
    \\
    \bottomrule
    \end{tabularx}
    \caption{Prompt templates used for text-to-motion generation and motion-to-text understanding.}
    \label{tab:prompt_templates}
\end{table*}


\end{document}